\PassOptionsToPackage{table}{xcolor}
\documentclass{article}
\usepackage[T1]{fontenc}
\usepackage{iclr2027_conference,times}

\usepackage{amsmath,amssymb,amsfonts,bm,mathtools}
\usepackage{booktabs,multirow,array,tabularx}
\usepackage{graphicx}
\usepackage{xcolor}
\usepackage{xspace}
\usepackage{microtype}
\usepackage{float}
\usepackage{placeins}
\usepackage{capt-of}
\usepackage{caption}
\usepackage{algorithm}
\usepackage{algpseudocode}
\makeatletter
\renewcommand{\floatc@ruled}[2]{{\@fs@cfont #1:} #2\par}
\makeatother
\usepackage{url}
\usepackage{hyperref}

\definecolor{gccblue}{HTML}{2878B5}
\definecolor{gccorange}{HTML}{F28E2B}
\definecolor{gccgreen}{HTML}{2A9D8F}
\definecolor{tablegroup}{HTML}{EAF2F8}
\definecolor{methodrow}{HTML}{EEEEEE}
\definecolor{algorithmcomment}{HTML}{84919D}
\definecolor{matchgreen}{HTML}{38CF55}
\definecolor{matchred}{HTML}{F34D49}
\definecolor{queryview}{HTML}{146B39}
\definecolor{renderview}{HTML}{1C53A7}
\algrenewcommand\algorithmicrequire{\textbf{Require:}}
\algrenewcommand\algorithmicensure{\textbf{Ensure:}}
\algrenewcommand\algorithmiccomment[1]{\hfill\textcolor{algorithmcomment}{\% #1}}
\hypersetup{colorlinks=true,citecolor=gccblue,linkcolor=gccblue,urlcolor=gccblue}
\hypersetup{%
  pdftitle={Matched, but Where? Query-Conditioned Point Prediction for 3DGS-based Visual Localization},
  pdfauthor={Zizhuo Li, Yifan Lu, Jiajun Le, Xingyu Jiang, Linfeng Tang, Hao Zhang, Jiayi Ma}}

\newcommand{\Gset}{\mathcal{G}}
\newcommand{\Oset}{\mathcal{O}}
\newcommand{\R}{\mathbb{R}}
\newcommand{\SO}{\mathrm{SO}}
\newcommand{\trans}{^{\mathsf T}}
\newcommand{\mat}[1]{\bm{#1}}
\newcommand{\vect}[1]{\bm{#1}}

\DeclareMathOperator*{\argminop}{arg\,min}
\DeclareMathOperator*{\argmaxop}{arg\,max}

\newcolumntype{Y}{>{\centering\arraybackslash}X}
\newcolumntype{L}[1]{>{\raggedright\arraybackslash}m{#1}}
\newcolumntype{C}[1]{>{\centering\arraybackslash}m{#1}}

\renewcommand{\arraystretch}{1.08}

\newsavebox{\nativeTableBox}
\newcommand{\fitnative}[1]{%
  \sbox{\nativeTableBox}{#1}%
  \ifdim\wd\nativeTableBox>\linewidth
    \resizebox{\linewidth}{!}{\usebox{\nativeTableBox}}%
  \else\usebox{\nativeTableBox}\fi}

\usepackage{arydshln}
\definecolor{rankfirst}{HTML}{DFF0D3}
\definecolor{ranksecond}{HTML}{FFF9D1}
\definecolor{rankthird}{HTML}{C1DFED}
\newcommand{\rankone}[1]{{\setlength{\fboxsep}{1pt}\colorbox{rankfirst}{\strut #1}}}
\newcommand{\ranktwo}[1]{{\setlength{\fboxsep}{1pt}\colorbox{ranksecond}{\strut #1}}}
\newcommand{\rankthree}[1]{{\setlength{\fboxsep}{1pt}\colorbox{rankthird}{\strut #1}}}
\newlength{\translationwidth}
\newlength{\rotationwidth}
\newlength{\recallwidth}
\newcommand{\metricbox}[4][c]{%
  {\setlength{\fboxsep}{0pt}%
   \colorbox{#2}{\makebox[#3][#1]{\strut #4}}}}
\newcommand{\metricpair}[4]{%
  \metricbox[r]{#1}{\translationwidth}{#2}/%
  \metricbox[l]{#3}{\rotationwidth}{#4}}
\newcommand{\recallcell}[2]{\metricbox{#1}{\recallwidth}{#2}}
\newcommand{\tablecategory}[2]{%
  \ifnum#1=1\relax
    \rotatebox[origin=c]{90}{#2}%
  \else
    \multirow{#1}{*}{\rotatebox[origin=c]{90}{#2}}%
  \fi}
\title{\raggedright Matched, but Where?\\
Query-Conditioned Point Prediction\\
for 3DGS-based Visual Localization}
\author{%
Zizhuo Li$^{1,3,\dagger}$, Yifan Lu$^{1,\dagger}$, Jiajun Le$^{1}$, Xingyu Jiang$^{4}$, \\
\textbf{Linfeng Tang$^{2,3,*}$, Hao Zhang$^{2}$, Jiayi Ma$^{2,*}$} \\
$^{1}$Electronic Information School, Wuhan University, Wuhan, China \\
$^{2}$School of Robotics, Wuhan University, Wuhan, China \\
$^{3}$Suzhou Institute of Wuhan University, Suzhou, China \\
$^{4}$School of Software Engineering, Huazhong University of Science and Technology, Wuhan, China \\
{\small\texttt{zizhuo\_li@whu.edu.cn, jiangxy998@hust.edu.cn,}} \\
{\small\texttt{\{yifanlu2024, jiajunle01, linfeng0419, zhpersonalbox, jyma2010\}@gmail.com}} \\
{\footnotesize $^{\dagger}$Equal contribution. \quad $^{*}$Corresponding authors.}
}

\iclrfinalcopy
\begin{document}
\maketitle

\begingroup
\renewcommand{\floatpagefraction}{0.9}
\captionsetup[table]{skip=3pt}
\setlength{\textfloatsep}{8pt plus 2pt minus 2pt}
\setlength{\floatsep}{7pt plus 2pt minus 2pt}
\setlength{\intextsep}{7pt plus 2pt minus 2pt}

\begin{abstract}
3D Gaussian Splatting (3DGS) has emerged as a powerful scene representation for visual localization, enabling direct matching between 2D image keypoints and 3D Gaussian primitives as well as efficient rendering for pose refinement. Existing direct matching methods typically assign the center of a matched Gaussian to the query keypoint. However, a Gaussian represents a volumetric region, and its center generally differs from the observed scene point. That is to say, a correct Gaussian match can therefore yield an inaccurate 3D coordinate, compromising PnP-based pose estimation. To address this limitation, we propose ReCoLoc, a region-to-coordinate framework that explicitly separates region retrieval from point prediction by equipping Gaussian landmarks with query-conditioned coordinate functions. Specifically, contribution-weighted identity encoding aggregates multiview descriptors using Gaussian rendering contributions, yielding reliable regional identities for retrieval. Query-conditioned coordinate decoding then predicts the corresponding 3D position within the retrieved Gaussian region from the query descriptor, thereby reducing the geometric error introduced by center-based assignment. Considering that retrieval and coordinate prediction both determine correspondence quality, correspondence-aware landmark selection jointly evaluates their reliability when constructing the localization map. Also, we introduce shared-subspace map compression, which jointly encodes identity descriptors and coordinate functions in a common low-dimensional basis, reducing direct-matching map storage substantially with little loss of localization accuracy. Experiments on Cambridge Landmarks, 7-Scenes, and 12-Scenes demonstrate that ReCoLoc outperforms current state-of-the-arts in terms of localization accuracy and recall. The code is available at \url{https://github.com/ZizhuoLi/ReCoLoc}.
\end{abstract}

\section{Introduction}
\label{sec:introduction}

Visual localization estimates the 6-DoF camera pose of a query image
within a pre-built scene map for applications such as augmented
reality, autonomous driving, and robotics. The choice of
scene representation determines how image observations are linked
to the mapped environment. Structure-based methods establish correspondences with
reconstructed 3D points~\citep{schonberger2016sfm,sarlin2019hloc},
whereas scene coordinate regression methods encode scene geometry
in neural networks and predict 3D coordinates from image
observations~\citep{brachmann2021dsac,brachmann2023ace}.

More recently, advances in neural rendering have introduced scene
representations that jointly model geometry and appearance~\citep{mildenhall2020nerf}. Among them, 3D Gaussian Splatting
(3DGS)~\citep{kerbl2023gaussians} combines explicit 3D primitives with
efficient rendering, making it particularly attractive for visual
localization. By associating visual descriptors with Gaussian
primitives, recent methods directly match 2D query keypoints to the
3D scene and recover the camera pose using a robust
Perspective-n-Point (PnP) solver. The same representation also
enables rendering-based pose refinement.
For instance, STDLoc~\citep{huang2025stdloc} obtains an initial pose
from sparse 2D-3D matches and refines it through dense matching
against rendered feature maps. Subsequent work improves the
Gaussian landmarks used in the direct matching stage.
ULF-Loc~\citep{gu2026ulfloc} constructs more reliable landmark
descriptors through geometry-weighted multiview feature fusion,
while SplitGS-Loc~\citep{lee2026splitgs} splits spatially extended
Gaussians into smaller primitives to reduce matching ambiguity.

Nevertheless, these methods still assign the center of a matched Gaussian as the 3D correspondence of a query keypoint. A Gaussian, however, represents a volumetric region rather than a single scene point: its center summarizes the region's spatial distribution but generally differs from the point observed by the keypoint, as shown in Fig.~\ref{fig:direct_comparison}a. Consequently, even when the correct Gaussian is identified, center-based assignment yields an inaccurate 2D-3D correspondence and introduces geometric error into PnP. Subdivision reduces this discrepancy by shrinking each primitive, but still retains center-based assignment, only at a finer scale. This motivates a landmark representation that retains the Gaussian's
regional extent while determining the corresponding 3D position
from the query observation, as illustrated in Fig.~\ref{fig:direct_comparison}b.

To this end, we propose ReCoLoc, a \emph{region-to-coordinate}
framework for 3DGS-based visual localization. Our key idea is to
treat each Gaussian as a retrievable 3D region and endow it with a
function that predicts a query-specific 3D position. This separates
identifying the relevant Gaussian from determining the point needed
for pose estimation. Specifically, to associate 2D keypoints
reliably with 3D regions, we introduce
\emph{contribution-weighted identity encoding}, which aggregates
multiview descriptors according to the Gaussian's rendering
contribution at their observed pixels. The resulting identity
descriptor favors observations strongly associated with that
region, facilitating retrieval across viewpoints. To determine
the corresponding point within the retrieved 3D region, we develop
\emph{query-conditioned coordinate decoding}. By associating
individual keypoint descriptors with local coordinates derived
from their camera rays, we fit a coordinate function that maps
local appearance to position within the region.
The query descriptor thus determines the 3D point returned by the
matched Gaussian for PnP-based pose estimation. Correspondence accuracy depends on both region retrieval
and coordinate prediction. We therefore devise
\emph{correspondence-aware landmark selection}, which scores both
steps on a separate subset of mapping views and
retains spatially distributed regions that produce reliable 2D-3D
matches. Equipping landmarks with coordinate functions also
increases their storage requirements. To reduce this cost,
\emph{shared-subspace map compression} represents the identity
descriptors and coordinate functions in a common low-dimensional
basis that accounts for both retrieval and coordinate prediction.
The resulting Tiny-ReCoLoc reduces direct-matching map storage by
85.1\% with little loss of localization accuracy.

Thorough experimentation across three public benchmarks affirms
ReCoLoc's promising 2D-3D matching capability and its benefits for
accurate visual localization. By treating region retrieval and point
prediction as distinct steps when forming 2D-3D correspondences
from Gaussian landmarks, ReCoLoc opens up exciting
prospects for
3DGS-based visual localization.

\begin{figure}[t]
  \centering
  \includegraphics[width=\linewidth]{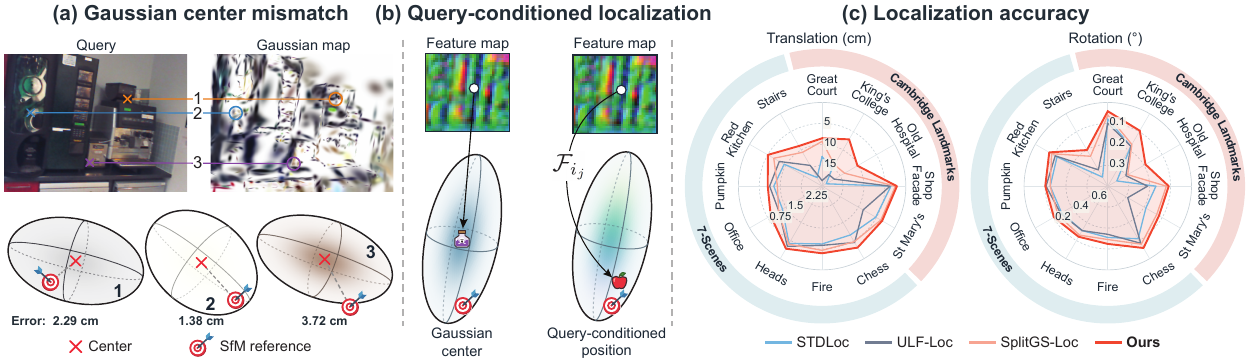}
  \caption{\textbf{Motivation and localization without pose refinement.}
  (a) Matched Gaussian centers deviate from the SfM reference points of the query keypoints.
  (b) ReCoLoc replaces the center with a query-conditioned position.
  (c) Per-scene median errors on Cambridge and 7-Scenes (outer is better).}
  \label{fig:direct_comparison}
\end{figure}

\section{Related Work}
\label{sec:related_work}

\paragraph{Structure-based localization.}
Structure-based methods estimate camera poses from
correspondences between 2D query features and reconstructed 3D
points. Research in this direction improves both map search and
feature matching. To search large point clouds efficiently,
Active Search~\citep{sattler2012active} combines 2D-to-3D matching
with an active 3D-to-2D search around established correspondences.
HLoc~\citep{sarlin2019hloc} adopts a hierarchical pipeline, using
image retrieval to restrict local feature matching to relevant
parts of the scene. Alongside these search strategies, learned
features and matchers improve the reliability of correspondences.
SuperPoint~\citep{detone2018superpoint} jointly learns keypoint
detection and description through self-supervision, while
SuperGlue~\citep{sarlin2020superglue} models feature interactions
with attention and matches them through optimal
transport.

\paragraph{Scene coordinate regression-based localization.}
Scene coordinate regression establishes 2D-3D correspondences
by predicting scene coordinates from image observations.
\citet{shotton2013scene} introduce this formulation using regression
forests for RGB-D relocalization.
DSAC*~\citep{brachmann2021dsac} combines neural coordinate prediction
with differentiable robust pose estimation, enabling end-to-end
training with RGB images and camera poses.
HSCNet~\citep{li2020scrnet} predicts scene coordinates in a
coarse-to-fine manner. It first classifies each pixel into scene
regions obtained by hierarchically clustering the 3D points, and then
regresses its position relative to the center of the predicted region.
More recent work improves the efficiency of learning and storing
scene-specific representations. For instance,
ACE~\citep{brachmann2023ace} accelerates mapping by training a
coordinate head on shuffled features from a pretrained encoder,
using a reprojection-loss curriculum. NeuMap~\citep{tang2023neumap}
addresses map compactness by encoding scene information in
spatially organized latent codes and decoding coordinates with a
shared Transformer. Its code-pruning mechanism controls
the storage required by the representation.

\paragraph{NeRF-based localization.}
Neural radiance fields enable localization using synthesized images,
features, and geometry. For pose regression and refinement,
DFNet~\citep{chen2022dfnet} uses exposure-adaptive view synthesis and
direct feature alignment to improve pose regression.
NeFeS~\citep{chen2024nefes} learns a dense feature field and refines
initial poses by minimizing the discrepancy between synthesized
and query features.
Another line uses radiance fields to establish explicit
correspondences for geometric pose estimation.
CROSSFIRE~\citep{moreau2023crossfire} jointly learns an image encoder
and a scene-specific descriptor field, then combines rendered
descriptors and depth to construct 2D-3D matches near a pose prior.
PNeRFLoc~\citep{zhao2024pnerfloc} incorporates localization features
into a point-based radiance field through feature adaptation, then
uses point matching for initial localization and photometric warping
for refinement. NeRFMatch~\citep{zhou2024nerfmatch}
instead learns to match query features to the intermediate features
of a pretrained NeRF, obtaining correspondences with rendered 3D
points for initial pose estimation and iterative refinement.

\paragraph{3DGS-based localization.}
The explicit Gaussian primitives in 3DGS~\citep{kerbl2023gaussians}
can be equipped with descriptors for direct 2D-3D matching.
GSplatLoc~\citep{sidorov2025gsplatloc}
distills local descriptors into Gaussians, while
STDLoc~\citep{huang2025stdloc} improves sparse matching through
landmark sampling and a scene-specific detector.
ULF-Loc~\citep{gu2026ulfloc} selects landmarks by keypoint consensus
and removes alpha-blending bias through geometry-weighted multiview
feature fusion. SplitGS-Loc~\citep{lee2026splitgs} uses rendering
contributions for landmark selection and feature aggregation, and
splits Gaussians to reduce many-to-one pixel-Gaussian ambiguity. These methods improve landmark
features and geometry but still assign a single coordinate to each
matched Gaussian. ReCoLoc revisits this landmark representation by
retaining the Gaussian as a 3D region and predicting the correspondence
coordinate from the query descriptor, making point determination an
explicit part of 2D-3D matching. Efficient rendering also enables pose refinement from RGB or feature renderings. GSplatLoc uses photometric warping, while
GS-CPR~\citep{liu2025gscpr} matches the query with a view rendered at
the initial pose and lifts the matches into 3D using rendered depth.
STDLoc performs dense matching against rendered feature maps, whereas
ULF-Loc matches the query with a rendered RGB image and filters coarse
matches by local geometric consistency.

\section{Methodology}
\label{sec:method}

ReCoLoc constructs Gaussian landmarks for query-dependent point
correspondences from posed mapping images and an RGB 3DGS
reconstruction. Let $\Gset$ be the set of Gaussian indices and
$\mathcal V$ the mapping views with known camera intrinsics and poses.
A pretrained local feature encoder $\phi$ extracts keypoints and computes
unit-length $D$-dimensional descriptors. As shown in
Fig.~\ref{fig:overview}, we first collect multiview observations to
encode regional identities and fit coordinate decoders, then select
landmarks by their correspondence quality. For the compact variant, a
shared subspace compresses the map for storage-efficient localization.

\begin{figure}[t]
  \centering
  \includegraphics[width=\linewidth]{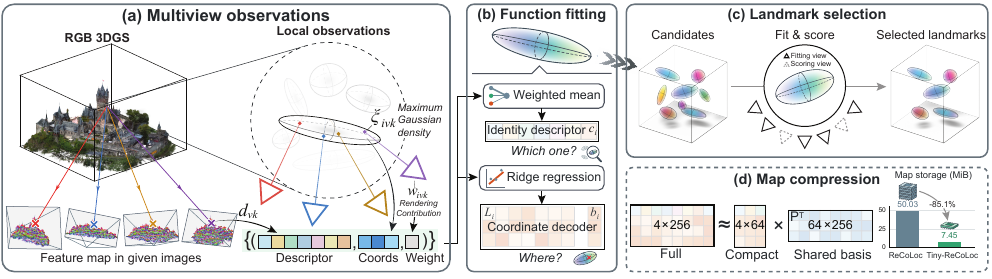}
  \caption{\textbf{Overview of ReCoLoc.} (a) Each mapping keypoint is
  associated with Gaussians through rendering contributions $w_{ivk}$ and
  provides its descriptor $\vect d_{vk}$ and a local coordinate
  $\vect\xi_{ivk}$ at the maximum Gaussian density along its ray. (b) A contribution-weighted mean gives the identity descriptor
  $\vect c_i$ that retrieves the Gaussian, and ridge regression fits the
  decoder $(\mat L_i,\vect b_i)$ that predicts the 3D position within it.
  (c) Candidates are selected by their correspondence quality on scoring
  views. (d) Tiny-ReCoLoc projects
  descriptors and decoders onto a shared basis $\mat P$.}
  \label{fig:overview}
\end{figure}

\subsection{Query-conditioned Gaussian landmarks}
\label{sec:region_representation}

To recover a point after identifying its Gaussian region, we associate
each Gaussian indexed by $i$ with a unit identity descriptor $\vect c_i\in\R^D$ and a coordinate decoder
$\mathcal{F}_i:\R^D\rightarrow\R^3$. Given a query keypoint $\vect u_j\in\R^2$ with
unit descriptor $\vect q_j\in\R^D$, where $j$ indexes query keypoints, we retrieve the Gaussian with the highest
descriptor similarity and apply its decoder to predict the 3D
coordinate. For the selected index set $\mathcal L\subseteq\Gset$ of $N$ landmarks, the
correspondence is obtained as
\begin{equation}
 i_j=\argmaxop_{i\in\mathcal L}\vect q_j\trans\vect c_i,
 \qquad
 \vect x_j=\mathcal{F}_{i_j}(\vect q_j).
 \label{eq:regional_matching}
\end{equation}
To account for the shape and scale of each region, we parameterize its
decoder in the Gaussian's local frame.
For center $\vect\mu_i\in\R^3$ and covariance
$\mat\Sigma_i=\mat H_i\mat H_i\trans$, the matrix
$\mat H_i=\mat R_i\operatorname{diag}(\vect s_i)$ contains the scaled
principal axes: $\mat R_i\in\SO(3)$ is the Gaussian rotation and
$\vect s_i\in\R_{>0}^3$ contains its axis scales. Here $\SO(3)$ denotes
the three-dimensional rotation group. A local coordinate $\vect\xi$ maps to the world point
$\vect\mu_i+\mat H_i\vect\xi$. We restrict local coordinates to
$\|\vect\xi\|_2\le\rho$, defining an ellipsoidal region around the
Gaussian center, with radius $\rho>0$ in the local frame.

\subsection{Multiview landmark construction}
\label{sec:region_identity}

\paragraph{Ray-guided observation construction.}
To describe a region and resolve positions within it, we collect
keypoint observations across the mapping views. In view $v$, a local
feature extractor $\phi$ extracts up to $M$ keypoints $\vect u_{vk}$, indexed by
$k$, with unit descriptors $\vect d_{vk}\in\R^D$. We use
SuperPoint~\citep{detone2018superpoint} by default. To associate these
image features with Gaussian $i$, we compute its front-to-back
rendering contribution at each keypoint pixel,
\begin{equation}
 w_{ivk}=\alpha_{iv}(\vect u_{vk})
 \prod_{\ell\prec_v i}\bigl(1-\alpha_{\ell v}(\vect u_{vk})\bigr),
 \label{eq:contribution_weight}
\end{equation}
where $\alpha_{iv}$ is the opacity-weighted projected Gaussian in view
$v$, and $\ell\prec_v i$ denotes Gaussians preceding $i$ in the
front-to-back rendering order.

We derive a local coordinate target for each association by
back-projecting the keypoint into a camera ray and finding the point
of maximum Gaussian density along it. Let $\vect C_v$ be the camera center and
$\vect r_{vk}$ the unit world-space bearing of keypoint $k$. For ray distance $t$,
the ray in the Gaussian frame is
$\vect o+t\vect h$, where
$\vect o=\mat H_i^{-1}(\vect C_v-\vect\mu_i)$ and
$\vect h=\mat H_i^{-1}\vect r_{vk}$. The target is
\begin{equation}
 t_{ivk}^{*}=-\frac{\vect h\trans\vect o}{\vect h\trans\vect h},
 \qquad
 \vect\xi_{ivk}=\vect o+t_{ivk}^{*}\vect h.
 \label{eq:ray_target}
\end{equation}
This construction places the target on the observed ray while
accounting for the Gaussian's anisotropic geometry. The target
thus reprojects exactly to its keypoint in the mapping view, while its
position along the ray follows the Gaussian's shape. We retain an
association when its contribution satisfies $w_{ivk}\ge\tau$, where $\tau$ is the association threshold,
its depth is positive ($t_{ivk}^{*}>0$), and
$\|\vect\xi_{ivk}\|_2\le\rho$. We denote the retained index pairs by $\Oset_i$ and store
$(\vect d_{vk},\vect\xi_{ivk},w_{ivk})$ for each $(v,k)\in\Oset_i$.

\paragraph{Contribution-weighted identity encoding.}
The identity descriptor should allow observations of the same region
to retrieve a common landmark across views. To obtain this regional
representation, we aggregate the descriptors in $\Oset_i$, using their
rendering contributions to weight each observation,
\begin{equation}
 \bar w_{ivk}=\frac{w_{ivk}}{\sum_{(v',k')\in\Oset_i}w_{iv'k'}},
 \qquad
 \bar{\vect d}_i=\sum_{(v,k)\in\Oset_i}\bar w_{ivk}\vect d_{vk},
 \qquad
 \vect c_i=\frac{\bar{\vect d}_i}{\|\bar{\vect d}_i\|_2}.
 \label{eq:identity_descriptor}
\end{equation}
Normalizing the weighted mean yields $\vect c_i$, which is used for
cosine-similarity retrieval in Eq.~\eqref{eq:regional_matching}.

\paragraph{Query-conditioned coordinate decoding.}
The aggregated descriptor identifies the region, but the individual
observations carry the appearance variations needed to distinguish
positions within it. To preserve this information, we fit an affine
decoder to the descriptor-coordinate pairs in $\Oset_i$,
\begin{equation}
 (\mat L_i,\vect b_i)=\argminop_{\mat L,\vect b}
 \sum_{(v,k)\in\Oset_i}\bar w_{ivk}
 \|\vect\xi_{ivk}-\mat L\vect d_{vk}-\vect b\|_2^2
 +\lambda\|\mat L\|_F^2,
 \quad \mat L_i\in\R^{3\times D}.
 \label{eq:coordinate_fit}
\end{equation}
Here $\lambda>0$ regularizes the descriptor-dependent coefficients
$\mat L_i$, while the intercept $\vect b_i\in\R^3$ is unpenalized;
$\|\cdot\|_F$ denotes the Frobenius norm. The weighted ridge
problem has a closed-form solution (Appendix~\ref{app:ridge_solution}). Writing the prediction for a query
descriptor $\vect q$ around the weighted target mean
$\bar{\vect\xi}_i=\sum_{(v,k)\in\Oset_i}\bar w_{ivk}\vect\xi_{ivk}$ gives
\begin{equation}
 \mat L_i\vect q+\vect b_i
 =\bar{\vect\xi}_i+\mat L_i(\vect q-\bar{\vect d}_i),
 \qquad
 \mathcal{F}_i(\vect q)=\vect\mu_i+
 \mat H_i\Pi_{\rho}(\mat L_i\vect q+\vect b_i),
 \label{eq:continuous_position}
\end{equation}
where $\Pi_{\rho}(\vect y)=\vect y/\max(1,\|\vect y\|_2/\rho)$
projects any $\vect y\in\R^3$ onto the local ball of radius $\rho$.
The query-dependent term $\mat L_i(\vect q-\bar{\vect d}_i)$ predicts
a displacement from the regional mean coordinate.

\subsection{Correspondence-aware landmark selection}
\label{sec:region_selection}

We select landmarks by jointly evaluating region retrieval and
coordinate prediction on a separate set of mapping views.
We partition the mapping views $\mathcal V$ into disjoint fitting views
$\mathcal V_{\mathrm{fit}}$ and scoring views
$\mathcal V_{\mathrm{score}}$.
Among Gaussians with enough observations across mapping views, we
sample a spatially distributed candidate pool $\mathcal C$ of at most
$C$ regions and fit their descriptors and decoders on
$\mathcal V_{\mathrm{fit}}$. Appendix~\ref{app:map_selection} gives the
observation-count thresholds and sampling procedure.

For each scoring view, we retrieve one candidate per keypoint and
predict its coordinate, following Eq.~\eqref{eq:regional_matching}.
Matches whose descriptor similarity exceeds the acceptance threshold
$\eta_{\mathrm{sim}}$ are retained.
For candidate $i$ in view $v$, let $\mathcal A_{iv}$ contain its
associated keypoints from $\Oset_i$, and let $\mathcal B_{iv}$ contain
the keypoints that retrieve it. We weight each keypoint in
$\mathcal A_{iv}\cap\mathcal B_{iv}$, which is both associated with the
Gaussian and retrieved by its descriptor, by its coordinate accuracy,
measured through the reprojection error
$e_{ivk}=\|\pi_v(\mathcal{F}_i(\vect d_{vk}))-\vect u_{vk}\|_2$ where $\pi_v$ projects a world point to pixels using the known
intrinsics and pose of mapping view $v$. For a nonempty region-view pair, the score is
\begin{equation}
 g_{iv}=\sum_{k\in\mathcal A_{iv}\cap\mathcal B_{iv}}
 \exp\!\left(-\frac{e_{ivk}^{2}}{2\sigma^{2}}\right),
 \qquad
 r_{iv}=\frac{2g_{iv}}{|\mathcal A_{iv}|+|\mathcal B_{iv}|}.
 \label{eq:region_view_quality}
\end{equation}
Here $\sigma>0$, measured in pixels, controls the reprojection tolerance. Predictions with
invalid projection or nonpositive depth contribute zero to $g_{iv}$.
The denominator accounts for missed associations and incorrect
retrievals, while the numerator rewards correctly retrieved keypoints
whose predicted coordinates reproject accurately. Consequently, a
region receives a high score when its descriptor and decoder together
produce reliable 2D-3D correspondences. The score $r_{iv}$ is thus
a soft Dice coefficient between the associated and retrieved keypoint sets.

To stabilize scores for regions observed in few scoring views, we
smooth the per-region average with a shared prior. Let $\mathcal V_i$
contain the views
with $|\mathcal A_{iv}|+|\mathcal B_{iv}|>0$, and let $r_0$ be the mean
score over all observed region-view pairs. We use
\begin{equation}
 Q_i=\frac{\sum_{v\in\mathcal V_i}r_{iv}+\kappa r_0}
 {|\mathcal V_i|+\kappa},
 \label{eq:region_quality}
\end{equation}
where $\kappa\ge0$ controls the prior strength. To preserve scene coverage,
we select $N$ landmarks by ranking $Q_i$ within spatial neighborhoods,
following STDLoc~\citep{huang2025stdloc}.
We then refit the selected descriptors and decoders on all mapping
views. Appendix~\ref{app:map_selection} gives the complete algorithm.

\subsection{Shared-subspace map compression}
\label{sec:compact_localization}

The identity descriptors and decoder matrices account for most of the
map storage. To obtain a compact representation for both retrieval
and coordinate prediction, we exploit their common descriptor space
and project them onto a shared low-dimensional basis.
Let $\mat C\in\R^{N\times D}$ stack the
identity descriptors and $\mat B\in\R^{3N\times D}$ stack the matrices
$\mat L_i$. We choose a shared basis
$\mat P\in\R^{D\times d_{\mathrm c}}$ with orthonormal columns, where
$d_{\mathrm c}<D$ is the compressed dimension, from the leading
eigenvectors of the joint scatter matrix
\begin{equation}
 \mat G=\frac{\mat C\trans\mat C}{\|\mat C\|_F^2}
       +\frac{\mat B\trans\mat B}{\|\mat B\|_F^2}.
 \label{eq:shared_basis}
\end{equation}
Including both components preserves directions used to identify regions
and to predict coordinates; the normalization balances their relative
reconstruction errors. A projected query $\vect z=\mat P\trans\vect q$ is
matched against $\vect a_i=\mat P\trans\vect c_i$ using
$\vect z\trans\vect a_i$, then mapped to local coordinates with
$\mat A_i=\mat L_i\mat P$.

To further reduce storage, we quantize each row of $\mat A_i$ with
its own scale. Let $\widehat{\mat A}_i$ be the dequantized matrix and
$\widetilde{\vect b}_i$ the corrected intercept that preserves the full
prediction at $\bar{\vect d}_i$. The compact coordinate function is
\begin{equation}
 \widetilde{\mathcal{F}}_i(\vect q)=\vect\mu_i+
 \mat H_i\Pi_\rho(\widehat{\mat A}_i\vect z+\widetilde{\vect b}_i).
 \label{eq:compact_inference}
\end{equation}
Appendix~\ref{app:compact_predictor} specifies the quantization and
mean-preserving correction.

\subsection{Camera re-localization}
\label{sec:camera_localization}

\paragraph{Direct 2D-3D matching for pose estimation.}
Given a query image, we extract local features, retrieve a Gaussian
region for each keypoint, and decode its 3D coordinate using
Eq.~\eqref{eq:regional_matching}. Correspondences above the descriptor
similarity threshold $\eta_{\mathrm{sim}}$ are passed to PoseLib
RANSAC-PnP~\citep{larsson2020poselib} to estimate the camera pose.
The compact variant projects query descriptors into the shared
subspace and follows the same procedure.

\paragraph{Pose refinement.}
\label{sec:pose_refinement}
To improve the initial estimate, we use the rendering capability of
the same RGB 3DGS reconstruction to establish correspondences near
the estimated viewpoint~\citep{liu2025gscpr}.
At each iteration, we render an RGB image and its expected depth,
and match the query to the rendered image using the semi-dense
matcher EDM~\citep{li2025edm}.
Back-projecting the rendered match locations
with their depths gives 3D points for the matched query pixels.
RANSAC-PnP estimates an updated pose, which provides the viewpoint
for the next refinement iteration.

\section{Experiments}
\label{sec:experiments}

\subsection{Experimental setup}
\label{sec:experimental_setup}

\paragraph{Datasets.}
We evaluate ReCoLoc on Cambridge Landmarks~\citep{kendall2015posenet}
for outdoor localization under viewpoint and illumination changes,
and on 7-Scenes~\citep{shotton2013scene} and
12-Scenes~\citep{valentin2016learning} for indoor localization in
texture-poor and repetitive environments.
For 7-Scenes and 12-Scenes, we use the SfM pseudo ground-truth
poses provided by \citet{brachmann2021pgt}. For Cambridge Landmarks,
we use the SfM reference poses of \citet{kendall2015posenet}.

\paragraph{Metrics.}
We report the median translation (cm) and rotation ($^\circ$) errors for each scene
and their averages across scenes. Localization recall measures the
percentage of query images whose translation and rotation errors are
both below the specified thresholds. Strict recall uses
15\,cm/$5^\circ$ on Cambridge and 1\,cm/$1^\circ$ on the indoor
datasets. To assess correspondence quality, we also report
correspondence accuracy, the fraction of 2D-3D matches with positive
depth and a reprojection error below 5 pixels under the ground-truth pose.

\paragraph{Baselines.}

We compare ReCoLoc with four families of visual localizers, including structure-based methods: AS (SIFT)~\citep{sattler2012active},
HLoc (SP+SG)~\citep{sarlin2019hloc,sarlin2020superglue}, and
DVLAD+R2D2~\citep{brachmann2021pgt}; scene coordinate regression-based methods: DSAC*~\citep{brachmann2021dsac}, ACE~\citep{brachmann2023ace}, and NeuMap~\citep{tang2023neumap};
NeRF-based methods: DFNet+NeFeS$_{50}$~\citep{chen2022dfnet,chen2024nefes},
CROSSFIRE~\citep{moreau2023crossfire}, PNeRFLoc~\citep{zhao2024pnerfloc},
and NeRFMatch~\citep{zhou2024nerfmatch}; and 3DGS-based methods: GSplatLoc~\citep{sidorov2025gsplatloc},
ACE+GS-CPR~\citep{liu2025gscpr}, STDLoc~\citep{huang2025stdloc},
ULF-Loc~\citep{gu2026ulfloc}, and SplitGS-Loc~\citep{lee2026splitgs}.

\paragraph{Implementation details.}
We train an RGB 3DGS reconstruction for each scene and freeze its
geometry before landmark construction; training details are given
in Appendix~\ref{app:rgb_3dgs}.
We use SuperPoint descriptors with $D=256$, extracting up to
$M=2{,}048$ keypoints per image and retaining
$N=20{,}000$ Gaussian landmarks per scene. We set the contribution
threshold to $\tau=0.05$, the local coordinate radius to $\rho=3$, the
ridge coefficient to $\lambda=10^{-3}$, the reprojection scale to
$\sigma=5$ pixels, and the score prior strength to $\kappa=4$.
Appendix~\ref{app:parameter_analysis} analyzes their sensitivity.
Tiny-ReCoLoc uses a shared dimension of $d_{\mathrm c}=64$, with 8-bit
coordinate coefficients and 16-bit floating-point descriptors and
auxiliary parameters. We estimate camera poses using PoseLib
RANSAC-PnP and apply refinement for two iterations on 7-Scenes and
one on 12-Scenes, rendering at $640\times480$ resolution.
All experiments run on an NVIDIA RTX 4090 GPU.

\subsection{Visual localization benchmark}
\label{sec:unrefined_comparison}

\paragraph{Results on Cambridge Landmarks.}
Table~\ref{tab:cambridge_sota} compares localization results on the
five outdoor scenes. Without pose refinement, ReCoLoc achieves an
average scene-median error of 6.3\,cm/$0.11^\circ$, reducing the
translation error of SplitGS-Loc (8.7\,cm/$0.15^\circ$) by 27.6\%. It
also surpasses the refined results of STDLoc and ULF-Loc
(8.7\,cm/$0.13^\circ$ and 8.7\,cm/$0.14^\circ$) and, as reported in
Table~\ref{tab:recall}, raises strict recall to 81.8\%, compared with 73.4\%
for SplitGS-Loc.
These results show the benefit of recovering query-dependent points
within the retrieved Gaussian regions for outdoor localization.

\begin{table}[!htb]
  \centering\small
  \caption{\textbf{Localization results on Cambridge Landmarks.} Median translation and rotation errors (cm/$^\circ$) are reported. The last column reports the average across scenes. PR denotes pose refinement for 3DGS-based methods. The \rankone{best}, \ranktwo{second-best}, and \rankthree{third-best} results are highlighted.}
  \label{tab:cambridge_sota}
  \scriptsize
  \setlength{\tabcolsep}{1.8pt}
  \renewcommand{\arraystretch}{1.0}
  \settowidth{\translationwidth}{00.0}
  \addtolength{\translationwidth}{1.4pt}
  \settowidth{\rotationwidth}{0.00}
  \addtolength{\rotationwidth}{1.4pt}
  \settowidth{\recallwidth}{000.0}
  \addtolength{\recallwidth}{1.4pt}
  \fitnative{%
  \begin{tabular}{clcccccc}
    \toprule
    & Method & Great Court & King\textquotesingle s College & Old Hospital & Shop Facade & St Mary\textquotesingle s & Avg.$\downarrow$ [cm/$^\circ$] \\
    \midrule
    \tablecategory{2}{Str} & AS (SIFT) & \metricpair{white}{24}{white}{0.13} & \metricpair{white}{13}{white}{0.22} & \metricpair{white}{20}{white}{0.36} & \metricpair{white}{4}{white}{0.21} & \metricpair{white}{8}{white}{0.25} & \metricpair{white}{13.8}{white}{0.23} \\
     & HLoc (SP+SG) & \metricpair{white}{17.7}{white}{0.11} & \metricpair{ranksecond}{11.0}{white}{0.20} & \metricpair{white}{15.1}{white}{0.31} & \metricpair{white}{4.2}{white}{0.20} & \metricpair{white}{7.0}{white}{0.22} & \metricpair{white}{11.0}{white}{0.21} \\
    \noalign{\vskip 1pt}\hdashline\noalign{\vskip 1pt}
    \tablecategory{3}{SCR} & DSAC* & \metricpair{white}{33.0}{white}{0.21} & \metricpair{white}{17.9}{white}{0.31} & \metricpair{white}{21.1}{white}{0.40} & \metricpair{white}{5.2}{white}{0.24} & \metricpair{white}{15.4}{white}{0.51} & \metricpair{white}{18.5}{white}{0.33} \\
     & ACE & \metricpair{white}{27.9}{white}{0.14} & \metricpair{white}{18.6}{white}{0.33} & \metricpair{white}{25.7}{white}{0.51} & \metricpair{white}{5.1}{white}{0.26} & \metricpair{white}{9.5}{white}{0.33} & \metricpair{white}{17.4}{white}{0.31} \\
     & NeuMap & \metricpair{rankfirst}{6}{white}{0.10} & \metricpair{white}{14}{white}{0.19} & \metricpair{white}{19}{white}{0.36} & \metricpair{white}{6}{white}{0.25} & \metricpair{white}{17}{white}{0.53} & \metricpair{white}{12.4}{white}{0.29} \\
    \noalign{\vskip 1pt}\hdashline\noalign{\vskip 1pt}
    \tablecategory{4}{NeRF} & DFNet+NeFeS$_{50}$ & - & \metricpair{white}{37}{white}{0.54} & \metricpair{white}{52}{white}{0.88} & \metricpair{white}{15}{white}{0.53} & \metricpair{white}{37}{white}{1.14} & \metricpair{white}{35.3}{white}{0.77} \\
     & CROSSFIRE & - & \metricpair{white}{47}{white}{0.7} & \metricpair{white}{43}{white}{0.7} & \metricpair{white}{20}{white}{1.2} & \metricpair{white}{39}{white}{1.4} & \metricpair{white}{37.3}{white}{1.00} \\
     & PNeRFLoc & \metricpair{white}{81}{white}{0.25} & \metricpair{white}{24}{white}{0.29} & \metricpair{white}{28}{white}{0.37} & \metricpair{white}{6}{white}{0.27} & \metricpair{white}{40}{white}{0.55} & \metricpair{white}{35.8}{white}{0.35} \\
     & NeRFMatch & \metricpair{white}{19.6}{white}{0.09} & \metricpair{rankthird}{12.5}{white}{0.23} & \metricpair{white}{20.9}{white}{0.38} & \metricpair{white}{8.4}{white}{0.40} & \metricpair{white}{10.9}{white}{0.35} & \metricpair{white}{14.5}{white}{0.29} \\
    \noalign{\vskip 1pt}\hdashline\noalign{\vskip 1pt}
    \tablecategory{9}{3DGS} & GSplatLoc & - & \metricpair{white}{31}{white}{0.49} & \metricpair{white}{16}{white}{0.68} & \metricpair{white}{4}{white}{0.34} & \metricpair{white}{14}{white}{0.42} & \metricpair{white}{16}{white}{0.48} \\
     & ACE+GS-CPR & - & \metricpair{white}{20}{white}{0.29} & \metricpair{white}{21}{white}{0.40} & \metricpair{white}{5}{white}{0.24} & \metricpair{white}{13}{white}{0.40} & \metricpair{white}{15}{white}{0.33} \\
     & STDLoc & \metricpair{white}{12.9}{white}{0.08} & \metricpair{white}{15.3}{white}{0.18} & \metricpair{white}{18.9}{white}{0.35} & \metricpair{white}{3.6}{white}{0.17} & \metricpair{white}{5.2}{rankthird}{0.19} & \metricpair{white}{11.2}{white}{0.19} \\
     & STDLoc (PR) & \metricpair{white}{11.5}{rankthird}{0.06} & \metricpair{white}{14.8}{rankthird}{0.16} & \metricpair{white}{11.3}{ranksecond}{0.21} & \metricpair{ranksecond}{2.5}{ranksecond}{0.12} & \metricpair{ranksecond}{3.6}{rankfirst}{0.12} & \metricpair{rankthird}{8.7}{ranksecond}{0.13} \\
     & ULF-Loc & \metricpair{white}{18.7}{white}{0.10} & \metricpair{white}{16.8}{white}{0.18} & \metricpair{white}{16.6}{white}{0.30} & \metricpair{white}{3.8}{white}{0.21} & \metricpair{white}{8.7}{white}{0.29} & \metricpair{white}{12.9}{white}{0.22} \\
     & ULF-Loc (PR) & \metricpair{white}{9.6}{ranksecond}{0.05} & \metricpair{white}{17.4}{white}{0.19} & \metricpair{ranksecond}{10.1}{rankfirst}{0.19} & \metricpair{rankthird}{2.7}{rankthird}{0.14} & \metricpair{rankthird}{3.8}{rankfirst}{0.12} & \metricpair{rankthird}{8.7}{rankthird}{0.14} \\
     & SplitGS-Loc & \metricpair{rankthird}{9.3}{rankthird}{0.06} & \metricpair{white}{14.1}{white}{0.17} & \metricpair{white}{13.8}{rankthird}{0.29} & \metricpair{ranksecond}{2.5}{ranksecond}{0.12} & \metricpair{rankthird}{3.8}{ranksecond}{0.13} & \metricpair{rankthird}{8.7}{white}{0.15} \\
    \rowcolor{methodrow}
     & \textbf{Tiny-ReCoLoc} & \metricpair{ranksecond}{8.6}{rankfirst}{0.04} & \metricpair{rankfirst}{7.1}{ranksecond}{0.10} & \metricpair{rankfirst}{9.8}{ranksecond}{0.21} & \metricpair{rankfirst}{2.1}{rankfirst}{0.11} & \metricpair{rankfirst}{3.4}{rankfirst}{0.12} & \metricpair{rankfirst}{6.2}{rankfirst}{0.11} \\
    \rowcolor{methodrow}
     & \textbf{ReCoLoc} & \metricpair{ranksecond}{8.6}{rankfirst}{0.04} & \metricpair{rankfirst}{7.1}{rankfirst}{0.09} & \metricpair{rankthird}{10.2}{rankfirst}{0.19} & \metricpair{rankfirst}{2.1}{rankfirst}{0.11} & \metricpair{rankfirst}{3.4}{rankfirst}{0.12} & \metricpair{ranksecond}{6.3}{rankfirst}{0.11} \\
    \bottomrule
  \end{tabular}}
\end{table}

\paragraph{Results on 7-Scenes.}
As shown in Table~\ref{tab:7scenes_sota}, ReCoLoc achieves an average
error of 0.78\,cm/$0.22^\circ$ through direct matching, compared with
1.32\,cm/$0.33^\circ$ for STDLoc, 1.11\,cm/$0.31^\circ$ for ULF-Loc,
and 1.0\,cm/$0.26^\circ$ for SplitGS-Loc; the per-scene errors on both datasets are shown in
Fig.~\ref{fig:direct_comparison}c. Refinement further reduces
the error to 0.55\,cm/$0.18^\circ$, compared with
0.6\,cm/$0.19^\circ$ for refined SplitGS-Loc. As reported in
Table~\ref{tab:recall}, the improvement is also reflected in strict recall,
which rises from 68.3\% to 80.3\%, compared with 73.3\% for refined ULF-Loc.

\begin{table}[!htb]
  \centering\small
  \caption{\textbf{Localization results on 7-Scenes.}}
  \label{tab:7scenes_sota}
  \scriptsize
  \setlength{\tabcolsep}{1.2pt}
  \renewcommand{\arraystretch}{1.0}
  \settowidth{\translationwidth}{00.00}
  \addtolength{\translationwidth}{1.4pt}
  \settowidth{\rotationwidth}{0.00}
  \addtolength{\rotationwidth}{1.4pt}
  \settowidth{\recallwidth}{000.0}
  \addtolength{\recallwidth}{1.4pt}
  \fitnative{%
  \begin{tabular}{clcccccccc}
    \toprule
    & Method & Chess & Fire & Heads & Office & Pumpkin & Red Kitchen & Stairs & Avg.$\downarrow$ [cm/$^\circ$] \\
    \midrule
    \tablecategory{3}{Str} & AS (SIFT) & \metricpair{white}{3}{white}{0.87} & \metricpair{white}{2}{white}{1.01} & \metricpair{white}{1}{white}{0.82} & \metricpair{white}{4}{white}{1.15} & \metricpair{white}{7}{white}{1.69} & \metricpair{white}{5}{white}{1.72} & \metricpair{white}{4}{white}{1.01} & \metricpair{white}{3.71}{white}{1.18} \\
     & HLoc (SP+SG) & \metricpair{white}{2.39}{white}{0.84} & \metricpair{white}{2.29}{white}{0.91} & \metricpair{white}{1.13}{white}{0.77} & \metricpair{white}{3.14}{white}{0.92} & \metricpair{white}{4.92}{white}{1.30} & \metricpair{white}{4.22}{white}{1.39} & \metricpair{white}{5.05}{white}{1.41} & \metricpair{white}{3.31}{white}{1.08} \\
     & DVLAD+R2D2 & \metricpair{white}{2.56}{white}{0.88} & \metricpair{white}{2.21}{white}{0.86} & \metricpair{white}{0.98}{white}{0.75} & \metricpair{white}{3.48}{white}{1.00} & \metricpair{white}{4.79}{white}{1.28} & \metricpair{white}{4.21}{white}{1.44} & \metricpair{white}{4.60}{white}{1.27} & \metricpair{white}{3.26}{white}{1.07} \\
    \noalign{\vskip 1pt}\hdashline\noalign{\vskip 1pt}
    \tablecategory{3}{SCR} & DSAC* & \metricpair{white}{0.50}{white}{0.17} & \metricpair{white}{0.78}{white}{0.29} & \metricpair{white}{0.50}{white}{0.34} & \metricpair{white}{1.19}{white}{0.35} & \metricpair{white}{1.19}{white}{0.29} & \metricpair{white}{0.72}{white}{0.21} & \metricpair{white}{2.65}{white}{0.78} & \metricpair{white}{1.07}{white}{0.35} \\
     & ACE & \metricpair{white}{0.55}{white}{0.18} & \metricpair{white}{0.83}{white}{0.33} & \metricpair{white}{0.53}{white}{0.33} & \metricpair{white}{1.05}{white}{0.29} & \metricpair{white}{1.06}{white}{0.22} & \metricpair{white}{0.77}{white}{0.21} & \metricpair{white}{2.89}{white}{0.81} & \metricpair{white}{1.10}{white}{0.34} \\
     & NeuMap & \metricpair{white}{2}{white}{0.81} & \metricpair{white}{3}{white}{1.11} & \metricpair{white}{2}{white}{1.17} & \metricpair{white}{3}{white}{0.98} & \metricpair{white}{4}{white}{1.11} & \metricpair{white}{4}{white}{1.33} & \metricpair{white}{4}{white}{1.12} & \metricpair{white}{3.14}{white}{1.09} \\
    \noalign{\vskip 1pt}\hdashline\noalign{\vskip 1pt}
    \tablecategory{4}{NeRF} & DFNet+NeFeS$_{50}$ & \metricpair{white}{2}{white}{0.57} & \metricpair{white}{2}{white}{0.74} & \metricpair{white}{2}{white}{1.28} & \metricpair{white}{2}{white}{0.56} & \metricpair{white}{2}{white}{0.55} & \metricpair{white}{2}{white}{0.57} & \metricpair{white}{5}{white}{1.28} & \metricpair{white}{2.43}{white}{0.79} \\
     & CROSSFIRE & \metricpair{white}{1}{white}{0.4} & \metricpair{white}{5}{white}{1.9} & \metricpair{white}{3}{white}{2.3} & \metricpair{white}{5}{white}{1.6} & \metricpair{white}{3}{white}{0.8} & \metricpair{white}{2}{white}{0.8} & \metricpair{white}{12}{white}{1.9} & \metricpair{white}{4.43}{white}{1.39} \\
     & PNeRFLoc & \metricpair{white}{2}{white}{0.80} & \metricpair{white}{2}{white}{0.88} & \metricpair{white}{1}{white}{0.83} & \metricpair{white}{3}{white}{1.05} & \metricpair{white}{6}{white}{1.51} & \metricpair{white}{5}{white}{1.54} & \metricpair{white}{32}{white}{5.73} & \metricpair{white}{7.29}{white}{1.76} \\
     & NeRFMatch & \metricpair{white}{0.95}{white}{0.30} & \metricpair{white}{1.11}{white}{0.41} & \metricpair{white}{1.34}{white}{0.92} & \metricpair{white}{3.09}{white}{0.87} & \metricpair{white}{2.21}{white}{0.60} & \metricpair{white}{1.03}{white}{0.28} & \metricpair{white}{9.26}{white}{1.74} & \metricpair{white}{2.71}{white}{0.73} \\
    \noalign{\vskip 1pt}\hdashline\noalign{\vskip 1pt}
    \tablecategory{11}{3DGS} & GSplatLoc & \metricpair{rankthird}{0.39}{white}{0.13} & \metricpair{white}{0.91}{white}{0.29} & \metricpair{white}{0.94}{white}{0.50} & \metricpair{white}{1.41}{white}{0.32} & \metricpair{white}{1.41}{white}{0.26} & \metricpair{white}{1.32}{white}{0.29} & \metricpair{white}{3.44}{white}{0.82} & \metricpair{white}{1.40}{white}{0.37} \\
     & ACE+GS-CPR & \metricpair{white}{0.5}{white}{0.15} & \metricpair{white}{0.6}{white}{0.25} & \metricpair{rankthird}{0.4}{white}{0.28} & \metricpair{white}{0.9}{white}{0.26} & \metricpair{white}{1.0}{white}{0.23} & \metricpair{white}{0.7}{white}{0.17} & \metricpair{white}{1.4}{white}{0.42} & \metricpair{white}{0.8}{white}{0.25} \\
     & STDLoc & \metricpair{white}{0.98}{white}{0.22} & \metricpair{white}{0.93}{white}{0.31} & \metricpair{white}{0.63}{white}{0.31} & \metricpair{white}{1.36}{white}{0.29} & \metricpair{white}{1.27}{white}{0.25} & \metricpair{white}{1.43}{white}{0.24} & \metricpair{white}{2.64}{white}{0.70} & \metricpair{white}{1.32}{white}{0.33} \\
     & STDLoc (PR) & \metricpair{white}{0.42}{white}{0.13} & \metricpair{rankthird}{0.52}{rankthird}{0.21} & \metricpair{white}{0.41}{white}{0.26} & \metricpair{rankthird}{0.74}{white}{0.21} & \metricpair{rankthird}{0.92}{white}{0.24} & \metricpair{rankthird}{0.59}{rankthird}{0.14} & \metricpair{rankthird}{1.20}{rankthird}{0.35} & \metricpair{rankthird}{0.68}{white}{0.22} \\
     & ULF-Loc & \metricpair{white}{0.67}{white}{0.17} & \metricpair{white}{0.88}{white}{0.34} & \metricpair{white}{0.51}{white}{0.31} & \metricpair{white}{1.21}{white}{0.28} & \metricpair{white}{1.12}{rankthird}{0.21} & \metricpair{white}{1.23}{white}{0.22} & \metricpair{white}{2.14}{white}{0.62} & \metricpair{white}{1.11}{white}{0.31} \\
     & ULF-Loc (PR) & \metricpair{white}{0.42}{ranksecond}{0.11} & \metricpair{ranksecond}{0.44}{ranksecond}{0.19} & \metricpair{ranksecond}{0.37}{ranksecond}{0.23} & \metricpair{white}{0.75}{rankthird}{0.20} & \metricpair{white}{0.99}{rankthird}{0.21} & \metricpair{white}{0.64}{ranksecond}{0.13} & \metricpair{white}{1.34}{rankthird}{0.35} & \metricpair{white}{0.71}{rankthird}{0.20} \\
     & SplitGS-Loc & \metricpair{white}{0.7}{white}{0.16} & \metricpair{white}{0.7}{white}{0.29} & \metricpair{white}{0.6}{white}{0.26} & \metricpair{white}{1.2}{white}{0.25} & \metricpair{white}{1.4}{white}{0.25} & \metricpair{white}{1.0}{white}{0.18} & \metricpair{white}{1.6}{white}{0.47} & \metricpair{white}{1.0}{white}{0.26} \\
     & SplitGS-Loc (PR) & \metricpair{ranksecond}{0.3}{ranksecond}{0.11} & \metricpair{rankfirst}{0.4}{rankfirst}{0.18} & \metricpair{rankthird}{0.4}{white}{0.27} & \metricpair{rankfirst}{0.6}{rankfirst}{0.16} & \metricpair{ranksecond}{0.9}{ranksecond}{0.20} & \metricpair{rankfirst}{0.4}{rankfirst}{0.12} & \metricpair{rankfirst}{0.9}{ranksecond}{0.28} & \metricpair{ranksecond}{0.6}{ranksecond}{0.19} \\
    \rowcolor{methodrow}
     & \textbf{Tiny-ReCoLoc} & \metricpair{methodrow}{0.46}{rankthird}{0.12} & \metricpair{methodrow}{0.59}{methodrow}{0.25} & \metricpair{methodrow}{0.41}{rankthird}{0.24} & \metricpair{methodrow}{0.88}{methodrow}{0.21} & \metricpair{methodrow}{1.05}{rankthird}{0.21} & \metricpair{methodrow}{0.76}{methodrow}{0.15} & \metricpair{methodrow}{1.34}{methodrow}{0.40} & \metricpair{methodrow}{0.79}{methodrow}{0.22} \\
    \rowcolor{methodrow}
     & \textbf{ReCoLoc} & \metricpair{methodrow}{0.46}{rankthird}{0.12} & \metricpair{methodrow}{0.60}{methodrow}{0.25} & \metricpair{methodrow}{0.41}{rankthird}{0.24} & \metricpair{methodrow}{0.87}{methodrow}{0.21} & \metricpair{methodrow}{1.05}{ranksecond}{0.20} & \metricpair{methodrow}{0.76}{methodrow}{0.15} & \metricpair{methodrow}{1.34}{methodrow}{0.40} & \metricpair{methodrow}{0.78}{methodrow}{0.22} \\
    \rowcolor{methodrow}
     & \textbf{ReCoLoc (PR)} & \metricpair{rankfirst}{0.27}{rankfirst}{0.08} & \metricpair{ranksecond}{0.44}{rankfirst}{0.18} & \metricpair{rankfirst}{0.29}{rankfirst}{0.20} & \metricpair{ranksecond}{0.68}{ranksecond}{0.19} & \metricpair{rankfirst}{0.77}{rankfirst}{0.18} & \metricpair{ranksecond}{0.48}{rankfirst}{0.12} & \metricpair{ranksecond}{0.94}{rankfirst}{0.27} & \metricpair{rankfirst}{0.55}{rankfirst}{0.18} \\
    \bottomrule
  \end{tabular}}
\end{table}

\paragraph{Results on 12-Scenes.}
As shown in Table~\ref{tab:12scenes_sota}, ReCoLoc achieves an average error of
0.33\,cm/$0.14^\circ$ before refinement, matching refined STDLoc. One refinement iteration reduces the
translation error to 0.31\,cm while retaining a rotation error of
$0.14^\circ$, and raises the strict recall in Table~\ref{tab:recall} from 94.9\% to
96.7\%, compared with 93.2\% for refined STDLoc.
Appendix~\ref{app:12scenes_results} provides per-scene
results.

\begin{table}[!htb]
\centering\small
\begin{minipage}[t]{0.33\textwidth}
  \vspace{0pt}\centering
  \captionof{table}{\raggedright\textbf{Localization \mbox{results} on 12-Scenes.}}
  \label{tab:12scenes_sota}
  \scriptsize
  \setlength{\tabcolsep}{1.6pt}
  \renewcommand{\arraystretch}{1.0}
  \settowidth{\translationwidth}{00.00}
  \addtolength{\translationwidth}{1.4pt}
  \settowidth{\rotationwidth}{0.00}
  \addtolength{\rotationwidth}{1.4pt}
  \settowidth{\recallwidth}{000.0}
  \addtolength{\recallwidth}{1.4pt}
  \fitnative{\begin{tabular}{clc}
    \toprule
    & Method & Avg.$\downarrow$ [cm/$^\circ$] \\
    \midrule
    \tablecategory{2}{SCR} & DSAC* & \metricpair{white}{0.5}{white}{0.25} \\
     & ACE & \metricpair{white}{0.7}{white}{0.26} \\
    \noalign{\vskip 1pt}\hdashline\noalign{\vskip 1pt}
    \tablecategory{1}{NeRF} & PNeRFLoc & \metricpair{white}{2.8}{white}{1.08} \\
    \noalign{\vskip 1pt}\hdashline\noalign{\vskip 1pt}
    \tablecategory{11}{3DGS} & GSplatLoc & \metricpair{white}{1.4}{white}{0.26} \\
     & ACE+GS-CPR & \metricpair{white}{0.5}{white}{0.21} \\
     & STDLoc & \metricpair{white}{0.56}{white}{0.25} \\
     & STDLoc (PR) & \metricpair{ranksecond}{0.33}{rankfirst}{0.14} \\
     & ULF-Loc & \metricpair{white}{0.50}{white}{0.21} \\
     & ULF-Loc (PR) & \metricpair{rankthird}{0.36}{ranksecond}{0.16} \\
     & SplitGS-Loc & \metricpair{white}{0.46}{white}{0.20} \\
     & SplitGS-Loc (PR) & \metricpair{white}{0.42}{rankthird}{0.18} \\
    \rowcolor{methodrow}
     & \textbf{Tiny-ReCoLoc} & \metricpair{ranksecond}{0.33}{rankfirst}{0.14} \\
    \rowcolor{methodrow}
     & \textbf{ReCoLoc} & \metricpair{ranksecond}{0.33}{rankfirst}{0.14} \\
    \rowcolor{methodrow}
     & \textbf{ReCoLoc (PR)} & \metricpair{rankfirst}{0.31}{rankfirst}{0.14} \\
    \bottomrule
  \end{tabular}}
\end{minipage}\hfill
\begin{minipage}[t]{0.65\textwidth}
  \vspace{0pt}\centering
  \captionof{table}{\textbf{Localization recall.} Mean scene recall (\%) $\uparrow$ at translation/rotation thresholds [cm/$^\circ$].}
  \label{tab:recall}
  \scriptsize
  \setlength{\tabcolsep}{1.2pt}
  \renewcommand{\arraystretch}{1.0}
  \settowidth{\translationwidth}{00.00}
  \addtolength{\translationwidth}{1.4pt}
  \settowidth{\rotationwidth}{0.00}
  \addtolength{\rotationwidth}{1.4pt}
  \settowidth{\recallwidth}{000.0}
  \addtolength{\recallwidth}{1.4pt}
  \fitnative{\begin{tabular}{l*{8}{c}}
    \toprule
    \multirow{2}{*}{Method} & \multicolumn{3}{c}{7-Scenes} & \multicolumn{3}{c}{12-Scenes} & \multicolumn{2}{c}{Cambridge} \\
    \cmidrule(lr){2-4}\cmidrule(lr){5-7}\cmidrule(lr){8-9}
    & [5/5] & [2/2] & [1/1] & [5/5] & [2/2] & [1/1] & [50/5] & [15/5] \\
    \midrule
    DSAC* & \recallcell{white}{97.8} & \recallcell{white}{80.7} & - & \recallcell{rankthird}{99.8} & \recallcell{white}{96.7} & - & - & - \\
    ACE & \recallcell{white}{97.1} & \recallcell{white}{83.3} & \recallcell{white}{56.3} & \recallcell{rankfirst}{100} & \recallcell{white}{97.2} & \recallcell{white}{75.0} & \recallcell{white}{78.7} & \recallcell{white}{43.1} \\
    GSplatLoc & \recallcell{white}{78.0} & - & \recallcell{white}{34.6} & \recallcell{white}{91.9} & \recallcell{white}{70.3} & \recallcell{white}{45.4} & - & - \\
    ACE+GS-CPR & \recallcell{rankfirst}{99.9} & \recallcell{rankthird}{92.9} & \recallcell{white}{66} & \recallcell{rankfirst}{100} & \recallcell{rankthird}{98.7} & \recallcell{white}{87.1} & \recallcell{white}{84.6} & \recallcell{white}{56.8} \\
    STDLoc & \recallcell{white}{96.9} & \recallcell{white}{79.5} & \recallcell{white}{40.1} & \recallcell{white}{98.7} & \recallcell{white}{96.2} & \recallcell{white}{82.4} & \recallcell{white}{92.4} & \recallcell{white}{65.5} \\
    STDLoc (PR) & \recallcell{rankthird}{99.2} & \recallcell{ranksecond}{93.5} & \recallcell{rankthird}{73.0} & \recallcell{white}{98.3} & \recallcell{white}{97.8} & \recallcell{white}{93.2} & \recallcell{white}{94.1} & \recallcell{white}{72.3} \\
    ULF-Loc & \recallcell{white}{98.0} & \recallcell{white}{84.4} & \recallcell{white}{50.0} & \recallcell{white}{98.8} & \recallcell{white}{97.5} & \recallcell{white}{87.6} & \recallcell{white}{88.2} & \recallcell{white}{58.6} \\
    ULF-Loc (PR) & \recallcell{white}{98.5} & \recallcell{white}{91.1} & \recallcell{ranksecond}{73.3} & \recallcell{white}{97.3} & \recallcell{white}{96.7} & \recallcell{white}{92.2} & \recallcell{white}{92.8} & \recallcell{white}{69.1} \\
    SplitGS-Loc & \recallcell{white}{98.9} & \recallcell{white}{88.3} & \recallcell{white}{52.4} & \recallcell{white}{99.4} & \recallcell{white}{98.4} & \recallcell{white}{89.8} & \recallcell{rankthird}{94.2} & \recallcell{rankthird}{73.4} \\
    SplitGS-Loc (PR) & \recallcell{ranksecond}{99.4} & \recallcell{white}{91.4} & \recallcell{white}{67.1} & \recallcell{white}{99.7} & \recallcell{ranksecond}{99.2} & \recallcell{white}{92.3} & - & - \\
    \rowcolor{methodrow}
    \textbf{Tiny-ReCoLoc} & \recallcell{methodrow}{99.1} & \recallcell{methodrow}{92.1} & \recallcell{methodrow}{68.3} & \recallcell{methodrow}{99.7} & \recallcell{ranksecond}{99.2} & \recallcell{rankthird}{94.8} & \recallcell{ranksecond}{95.9} & \recallcell{ranksecond}{81.0} \\
    \rowcolor{methodrow}
    \textbf{ReCoLoc} & \recallcell{methodrow}{99.1} & \recallcell{methodrow}{92.2} & \recallcell{methodrow}{68.3} & \recallcell{methodrow}{99.7} & \recallcell{ranksecond}{99.2} & \recallcell{ranksecond}{94.9} & \recallcell{rankfirst}{96.0} & \recallcell{rankfirst}{81.8} \\
    \rowcolor{methodrow}
    \textbf{ReCoLoc (PR)} & \recallcell{ranksecond}{99.4} & \recallcell{rankfirst}{95.2} & \recallcell{rankfirst}{80.3} & \recallcell{ranksecond}{99.9} & \recallcell{rankfirst}{99.5} & \recallcell{rankfirst}{96.7} & - & - \\
    \bottomrule
  \end{tabular}}
\end{minipage}
\end{table}

\paragraph{Compact representation.}
Tiny-ReCoLoc projects the identity descriptors and coordinate
functions into a shared 64-dimensional space. It requires
7.45\,MiB per scene, compared with 50.03\,MiB for the full map,
an 85.1\% reduction. Across Cambridge, 7-Scenes, and 12-Scenes,
strict recall decreases only by 0.75, 0.07, and 0.10 percentage points,
respectively. These results show that the shared representation
substantially reduces storage while preserving localization accuracy.
Tables~\ref{tab:cambridge_sota}-\ref{tab:recall} report its results
without refinement; Appendix~\ref{app:compact_analysis} examines the
storage-accuracy trade-off across descriptor dimensions.

\subsection{Understanding ReCoLoc}
\label{sec:understanding}

\paragraph{From region retrieval to point coordinates.}

To isolate the effect of query-conditioned coordinate prediction, we fix Gaussian retrieval and compare three coordinate outputs in Table~\ref{tab:coordinate_prediction}: the Gaussian center, the contribution-weighted mean of its fitting targets, and the decoder prediction. We evaluate
both joint-selected maps and observation-selected maps, whose landmarks
are ranked by effective observation count. Within each map, the three coordinate
outputs use identical Gaussian matches.

\begin{table}[!htb]
\centering\small
\caption{\textbf{Coordinate prediction from the same Gaussian matches.} Error is the scene-averaged median (cm/$^\circ$). $R$ is recall (\%) at 15\,cm/$5^\circ$ on Cambridge and 1\,cm/$1^\circ$ indoors; $C$ is correspondence accuracy (\%) at 5 pixels.}
\label{tab:coordinate_prediction}
\scriptsize\setlength{\tabcolsep}{3.3pt}
\begin{tabular}{llccccccccc}
\toprule
\multirow{2}{*}[-0.6ex]{Dataset} & \multicolumn{1}{l}{\multirow{2}{*}[-0.6ex]{Map selection}} & \multicolumn{3}{c}{Center} & \multicolumn{3}{c}{Weighted mean} & \multicolumn{3}{c}{Decoder} \\
\cmidrule(lr){3-5}\cmidrule(lr){6-8}\cmidrule(lr){9-11}
 & & Error$\downarrow$ & $R\uparrow$ & $C\uparrow$ & Error$\downarrow$ & $R\uparrow$ & $C\uparrow$ & Error$\downarrow$ & $R\uparrow$ & $C\uparrow$ \\
\midrule
 & Observation-selected & 11.0/0.20 & 67.26 & 8.09 & 8.2/0.14 & 75.16 & 13.80 & \textbf{6.6/0.12} & \textbf{80.37} & \textbf{19.52} \\
\rowcolor{methodrow}
\cellcolor{white}\multirow{-2}{*}{\textit{Cambridge}} & Joint-selected & 9.1/0.17 & 73.68 & 10.09 & 7.8/0.13 & 75.55 & 17.62 & \textbf{6.3/0.11} & \textbf{81.78} & \textbf{22.82} \\
\midrule
 & Observation-selected & 1.52/0.33 & 23.94 & 23.84 & 1.03/0.27 & 52.31 & 31.92 & \textbf{0.82/0.23} & \textbf{65.18} & \textbf{43.70} \\
\rowcolor{methodrow}
\cellcolor{white}\multirow{-2}{*}{\textit{7-Scenes}} & Joint-selected & 1.42/0.32 & 28.30 & 26.45 & 0.95/0.25 & 58.09 & 35.02 & \textbf{0.78/0.22} & \textbf{68.33} & \textbf{45.65} \\
\midrule
 & Observation-selected & 0.65/0.29 & 75.62 & 10.68 & 0.42/0.18 & 90.41 & 18.11 & \textbf{0.35/0.15} & \textbf{93.21} & \textbf{29.32} \\
\rowcolor{methodrow}
\cellcolor{white}\multirow{-2}{*}{\textit{12-Scenes}} & Joint-selected & 0.54/0.24 & 83.85 & 13.93 & 0.38/0.17 & 93.03 & 22.27 & \textbf{0.33/0.14} & \textbf{94.94} & \textbf{32.57} \\
\bottomrule
\end{tabular}
\end{table}

On the full method's joint-selected maps, the decoder consistently improves both strict pose recall and correspondence accuracy over the two query-independent coordinate baselines across all three datasets. Relative to the weighted mean, strict recall increases by 6.23, 10.24, and 1.91 percentage points on Cambridge, 7-Scenes, and 12-Scenes, respectively. Similar improvements are observed on observation-selected maps. These consistent gains across both map-selection strategies demonstrate the benefit of query-conditioned coordinate prediction. By comparison, the joint criterion raises the decoder's strict recall over observation-based selection by 1.41, 3.15, and 1.73 percentage points. The gain of ReCoLoc thus stems mainly from query-conditioned decoding.

{
\paragraph{Geometric accuracy of decoded coordinates.}
We next measure the decoded points against reference 3D points, taken
from SfM tracks triangulated at the reference poses and retained when
they reproject within 4 pixels of the query keypoint. For matches whose
retrieved Gaussian contributes to the query pixel, we decompose the 3D
error into a lateral component and a component along the query ray. In
Table~\ref{tab:decoder_geometry}(a), the decoder reduces the lateral
error of the center from 1.32 to 0.63\,cm on 7-Scenes and from 0.58 to
0.22\,cm on 12-Scenes, while the along-ray error changes by at most
0.05\,cm. On Cambridge, the lateral error drops from 10.5 to 3.2\,cm.
Notably, the lateral component determines the reprojection error in
PnP, since a point displaced along the query ray projects to the same
pixel under the correct pose. The decoder therefore corrects the part
of the 3D error that governs pose accuracy.
Table~\ref{tab:decoder_geometry}(b) further examines SfM tracks whose
observations fall in the same Gaussian. The maximum-density targets lie
closer to the triangulated point than the center and the weighted mean,
and their dispersion across views is 6 to 10 times smaller than this
distance. That is to say, the targets of one track cluster around a
common location. Fitting the decoder across views further reduces the
dispersion by more than 20\%.

\begin{table}[!htb]
\centering\small
\caption{\textbf{Geometric analysis of decoded coordinates.} (a) Scene-averaged median 3D errors (cm) on query images. (b) Median distance to the SfM point and mean dispersion across views (cm) for tracks observed in one Gaussian.}
\label{tab:decoder_geometry}
\begin{minipage}[t]{0.54\linewidth}
\vspace{0pt}\centering\scriptsize\setlength{\tabcolsep}{2.5pt}
\begin{tabular}{lcccccc}
\toprule
\multirow{2}{*}[-0.6ex]{Error} & \multicolumn{3}{c}{7-Scenes} & \multicolumn{3}{c}{12-Scenes} \\
\cmidrule(lr){2-4}\cmidrule(lr){5-7}
 & Center & Mean & Decoder & Center & Mean & Decoder \\
\midrule
3D error & 3.42 & 2.82 & \textbf{2.64} & 1.61 & 1.33 & \textbf{1.26} \\
Lateral component & 1.32 & 0.84 & \textbf{0.63} & 0.58 & 0.32 & \textbf{0.22} \\
Along-ray component & 2.52 & 2.50 & \textbf{2.47} & 1.24 & 1.22 & \textbf{1.21} \\
Error $<$ 1\,cm (\%) & 12.1 & 18.9 & \textbf{22.0} & 30.5 & 39.7 & \textbf{42.5} \\
\bottomrule
\end{tabular}
\par\vspace{3pt}\textbf{(a) 3D error of predicted points.}
\end{minipage}\hfill
\begin{minipage}[t]{0.44\linewidth}
\vspace{0pt}\centering\scriptsize\setlength{\tabcolsep}{2.5pt}
\begin{tabular}{lccc}
\toprule
 & 7-Scenes & 12-Scenes & Cambridge \\
\midrule
Center $\rightarrow$ SfM point & 6.75 & 2.93 & 45.03 \\
Mean $\rightarrow$ SfM point & 6.16 & 2.59 & 42.25 \\
Target $\rightarrow$ SfM point & \textbf{5.83} & \textbf{2.35} & \textbf{37.82} \\
Decoder $\rightarrow$ SfM point & 5.84 & 2.38 & 38.26 \\
\midrule
Target dispersion & 0.56 & 0.39 & 4.31 \\
Decoder dispersion & \textbf{0.42} & \textbf{0.27} & \textbf{3.42} \\
\bottomrule
\end{tabular}
\par\vspace{3pt}\textbf{(b) Cross-view consistency.}
\end{minipage}
\end{table}
}

\paragraph{Retrieving the Gaussian region.}
The decoder relies on retrieving the correct region. To evaluate
retrieval, we compare our identity
descriptor with the feature-registration rules of ULF-Loc and
SplitGS-Loc on Cambridge. We construct descriptors on the same Gaussian
geometry using fitting views, then measure Top-1 association accuracy
on the scoring views. A Gaussian contributing to the query pixel
is a positive association; queries with at least one such association
in the common valid map are evaluated. As shown in
Table~\ref{tab:identity_retrieval}, our descriptor achieves 21.26\% average accuracy,
compared with 9.75\% for ULF-Loc registration and 15.39\% for SplitGS-Loc
registration.
\begin{table}[!htb]
\centering\small
\caption{\textbf{Identity retrieval on Cambridge.} Top-1 Gaussian association accuracy (\%) on the scoring views.}
\label{tab:identity_retrieval}
\scriptsize\setlength{\tabcolsep}{4pt}
\begin{tabular}{lcccccc}
\toprule
Registration rule & Great Court & King\textquotesingle s & Hospital & Shop & St Mary\textquotesingle s & Avg.$\uparrow$ \\
\midrule
ULF-Loc & 15.79 & 12.33 & 7.22 & 7.54 & 5.87 & 9.75 \\
SplitGS-Loc & 20.80 & 19.60 & 9.03 & 13.71 & 13.78 & 15.39 \\
\rowcolor{methodrow}
ReCoLoc & \textbf{25.35} & \textbf{30.89} & \textbf{12.21} & \textbf{18.19} & \textbf{19.66} & \textbf{21.26} \\
\bottomrule
\end{tabular}
\end{table}

\paragraph{Multiple keypoints within one Gaussian.}
To examine how the decoder handles keypoints that retrieve the same
region, we group correspondences by Gaussian identity within each query
image. A single identity is retrieved once; a shared identity is
retrieved by two or more keypoints. Shared identities account for
32.5\%, 48.4\%, and 54.6\% of correspondences on Cambridge, 7-Scenes,
and 12-Scenes, respectively. Table~\ref{tab:shared_identity} reports correspondence
accuracy in both groups and, for keypoint pairs sharing an identity, the
fraction for which both correspondences are correct.

The decoder improves correspondence accuracy for both single and shared
identities. For example, on 7-Scenes, accuracy increases from 31.38\%
to 48.35\% for single identities and from 21.18\% to 42.76\% for shared
identities. Among pairs assigned to the same Gaussian, the fraction with
both correspondences correct increases from 4.82\% to 20.97\%. That is to say, a
query-conditioned function can place different keypoints at
different locations within a shared region, while also improving point
coordinates when the Gaussian is retrieved only once.

\begin{table}[H]
\centering\small
\caption{\textbf{Correspondence accuracy for single and shared Gaussian identities.} Single and Shared give the percentage of correct correspondences; Both gives the percentage of shared-identity pairs with two correct correspondences.}
\label{tab:shared_identity}
\begin{minipage}[t]{0.32\linewidth}
\centering\scriptsize\setlength{\tabcolsep}{2.5pt}
\begin{tabular}{lccc}
\toprule
Output & Single & Shared & Both \\
\midrule
Center & 12.73 & 4.61 & 0.04 \\
Mean & 22.16 & 8.23 & 0.08 \\
\rowcolor{methodrow}
ReCoLoc & \textbf{27.80} & \textbf{12.50} & \textbf{1.18} \\
\bottomrule
\end{tabular}
\par\vspace{3pt}\textbf{(a) Cambridge.} 32.5\% shared.
\end{minipage}\hfill
\begin{minipage}[t]{0.32\linewidth}
\centering\scriptsize\setlength{\tabcolsep}{2.5pt}
\begin{tabular}{lccc}
\toprule
Output & Single & Shared & Both \\
\midrule
Center & 31.38 & 21.18 & 4.82 \\
Mean & 40.72 & 28.93 & 7.44 \\
\rowcolor{methodrow}
ReCoLoc & \textbf{48.35} & \textbf{42.76} & \textbf{20.97} \\
\bottomrule
\end{tabular}
\par\vspace{3pt}\textbf{(b) 7-Scenes.} 48.4\% shared.
\end{minipage}\hfill
\begin{minipage}[t]{0.32\linewidth}
\centering\scriptsize\setlength{\tabcolsep}{2.5pt}
\begin{tabular}{lccc}
\toprule
Output & Single & Shared & Both \\
\midrule
Center & 15.76 & 12.42 & 1.68 \\
Mean & 25.22 & 19.82 & 3.09 \\
\rowcolor{methodrow}
ReCoLoc & \textbf{33.50} & \textbf{31.80} & \textbf{10.71} \\
\bottomrule
\end{tabular}
\par\vspace{3pt}\textbf{(c) 12-Scenes.} 54.6\% shared.
\end{minipage}
\end{table}

{
\paragraph{Gaussian regions versus SfM points.}
To compare Gaussian regions with conventional point landmarks, we
build SfM-point maps on all 24 scenes within the same pipeline. We
triangulate the same SuperPoint keypoints at the mapping poses, and each
SfM point takes its track-averaged descriptor as identity and its
triangulated position as coordinate. Landmark selection, PnP, and pose
refinement follow ReCoLoc. Table~\ref{tab:sfm_points} compares the two
landmark types at equal landmark count, at equal storage, and with all
triangulated points. With 20,000 landmarks each, ReCoLoc exceeds SfM
points by 28.40, 0.65, and 9.11 percentage points in strict recall on
7-Scenes, 12-Scenes, and Cambridge. At equal storage, Tiny-ReCoLoc
leads by 30.74, 1.37, and 10.00 points at 7.45\,MiB, and ReCoLoc by
19.99, 0.33, and 2.11 points at 50\,MiB. Even with all
triangulated points, on average 287k points and 145.8\,MiB per scene,
ReCoLoc leads by 21.16, 0.52, and 2.85 points, and by 3.22 and 0.09
points after refinement. An SfM point returns a single 3D location,
whereas a Gaussian region with a decoder places different query
keypoints at different locations.

\begin{table}[!htb]
\centering\small
\caption{\textbf{Gaussian regions versus SfM points.} Strict recall (\%). Count and map size are per-scene averages. $^\dagger$Shop Facade has 45,857 usable points (Cambridge average 44.7\,MiB). $^\ddagger$436k, 242k, and 186k points (221.5, 123.0, and 94.6\,MiB) on 7-Scenes, 12-Scenes, and Cambridge.}
\label{tab:sfm_points}
\scriptsize\setlength{\tabcolsep}{5pt}
\begin{tabular}{lcccccccc}
\toprule
\multirow{2}{*}[-0.6ex]{Landmarks} & \multirow{2}{*}[-0.6ex]{Count} & \multirow{2}{*}[-0.6ex]{Map [MiB]} & \multicolumn{3}{c}{Without refinement} & \multicolumn{2}{c}{With refinement} \\
\cmidrule(lr){4-6}\cmidrule(lr){7-8}
 & & & 7-Scenes & 12-Scenes & Cambridge & 7-Scenes & 12-Scenes \\
\midrule
SfM points, equal count & 20,000 & 10.2 & 39.93 & 94.29 & 72.67 & 76.26 & 96.29 \\
SfM points, equal Tiny storage & 14,658 & 7.45 & 37.51 & 93.46 & 71.03 & 75.99 & 96.09 \\
SfM points, equal full storage & 98,424$^\dagger$ & 50.0$^\dagger$ & 48.34 & 94.61 & 79.67 & 77.12 & 96.44 \\
SfM points, all & 287k$^\ddagger$ & 145.8$^\ddagger$ & 47.17 & 94.42 & 78.93 & 77.07 & 96.56 \\
\rowcolor{methodrow}
\textbf{Tiny-ReCoLoc} & 20,000 & 7.45 & 68.25 & 94.83 & 81.03 & \textbf{80.29} & 96.54 \\
\rowcolor{methodrow}
\textbf{ReCoLoc} & 20,000 & 50.03 & \textbf{68.33} & \textbf{94.94} & \textbf{81.78} & \textbf{80.29} & \textbf{96.65} \\
\bottomrule
\end{tabular}
\end{table}

Additional analyses of the selection score, region definitions, decoder
generalization, retrieval outcomes, refinement protocols, and robustness
are given in Appendices~\ref{app:design_analysis}-\ref{app:robustness}.
}

\begin{samepage}
\section{Conclusion}
\label{sec:conclusion}

This paper presents ReCoLoc, a region-to-coordinate framework for
3DGS-based visual localization. To overcome the coordinate discrepancy
caused by center-based assignment, we endow Gaussian landmarks with
query-conditioned coordinate functions. Contribution-weighted identity
encoding retrieves the relevant region, and coordinate decoding
determines the corresponding point, making point determination an
explicit part of 2D-3D matching. Considering that correspondence
quality depends on both operations, we devise a joint criterion to
select reliable landmarks. To reduce their storage cost, we further
develop a shared-subspace representation that compresses descriptors
and coordinate functions together. Extensive evaluations conducted across three localization benchmarks showcase ReCoLoc's superiority for accurate 3DGS-based visual
localization.\par
\end{samepage}

\endgroup

\subsection*{AI use statement}
In this work, generative AI tools were used for language editing, including rephrasing and grammar checking, for checking bibliographic metadata, and for assisting in diagnosing software issues during development. All AI-assisted revisions, bibliographic checks, and diagnostic suggestions were carefully reviewed by the authors. Generative AI tools were not used to generate research ideas, design the proposed method or experiments, write or implement code, process or generate data, or interpret the experimental results. We take full responsibility for the final content of this work, including its text, code, claims, and experimental results.

\subsection*{Reproducibility statement}
Section~\ref{sec:method} and Algorithms~\ref{alg:map_selection}-\ref{alg:spatial_selection} specify landmark construction, selection, and compression, and Section~\ref{sec:experimental_setup} lists the parameters used in all experiments. Appendix~\ref{app:method_details} provides the 3DGS reconstruction settings, the mapping-view split and candidate settings, the quantization procedure, the localization settings, and the closed-form coordinate fit. Appendix~\ref{app:cost} describes the hardware and timing protocol. All datasets are public, and Section~\ref{sec:experimental_setup} identifies the reference poses used for evaluation.

\subsubsection*{Acknowledgments}
This work was supported by the NSFC (62606372, 62602480, 62676289), the Basic Research Program of Jiangsu (BK20260523, BK20260528), and the CPSF (GZB20260394, 2026M791672, GZB20260061, 2026M791669). The numerical calculations in this paper have been done on the supercomputing system in the Supercomputing Center of Wuhan University.

\bibliography{references}
\bibliographystyle{iclr2027_conference}
\clearpage
\appendix

\section{Additional Method Details}
\label{app:method_details}

\subsection{RGB 3D Gaussian scene reconstruction}
\label{app:rgb_3dgs}

\paragraph{Scene representation.}
We reconstruct each scene with RGB 3DGS~\citep{kerbl2023gaussians}
to obtain the geometry of regional landmarks and the appearance used
for pose refinement. Each primitive has a 3D center, an anisotropic
covariance, an opacity, and spherical harmonic (SH) coefficients for
view-dependent color. Projecting the primitives into a camera and
compositing them in depth order produces an RGB image. The Gaussian
regions form ReCoLoc's landmarks, while their rendering contributions
associate mapping keypoints with those regions.

\paragraph{Reconstruction objective.}
We initialize Gaussian centers and colors from the SfM point cloud
and optimize the scene using posed mapping images. For mapping view $v$, let $I_v$ be its RGB
image and $\hat I_v$ the corresponding rendering. We optimize
\begin{equation}
 \mathcal L_{\mathrm{RGB}}=
 (1-\lambda_{\mathrm{SSIM}})\ell_1(\hat I_v,I_v)
 +\lambda_{\mathrm{SSIM}}\bigl(1-\operatorname{SSIM}(\hat I_v,I_v)\bigr),
 \label{eq:rgb_reconstruction}
\end{equation}
where $\ell_1$ is the mean absolute pixel error,
$\operatorname{SSIM}$ is structural similarity, and
$\lambda_{\mathrm{SSIM}}=0.2$ balances the two terms.
The resulting geometry and appearance are learned from RGB supervision.

\paragraph{Training settings.}
We use Adam for 30,000 iterations, sampling one mapping image per
iteration. Images are rendered with an antialiased rasterizer and a
white background, limiting the longest edge to 640 pixels while
preserving the aspect ratio. Cambridge uses undistorted images with
object and invalid-border masks; sky pixels in the target are set
to the background color. SH degree starts at zero and increases by
one every 1,000 iterations, up to degree three. Table~\ref{tab:rgb_training}
lists the learning rates and densification thresholds. Position
learning rates decay exponentially over training and are multiplied
by the scene extent, following the 3DGS parameterization.

\begin{table}[htbp]
 \centering
 \caption{\textbf{RGB 3DGS training settings.}
 Learning rates are shared across scenes within each dataset.
 Position rates are listed before scaling by the scene extent.}
 \label{tab:rgb_training}
 \small
 \setlength{\tabcolsep}{10pt}
 \begin{tabular}{lcc}
 \toprule
 Setting & Cambridge & 7-Scenes/12-Scenes \\
 \midrule
 Initial position learning rate & $1.6\times10^{-5}$ & $1.6\times10^{-4}$ \\
 Final position learning rate & $1.6\times10^{-6}$ & $1.6\times10^{-6}$ \\
 Scale learning rate & $1.0\times10^{-3}$ & $5.0\times10^{-3}$ \\
 Rotation learning rate & $1.0\times10^{-3}$ & $1.0\times10^{-3}$ \\
 Opacity learning rate & $5.0\times10^{-2}$ & $5.0\times10^{-2}$ \\
 Degree-zero SH learning rate & $2.5\times10^{-3}$ & $2.5\times10^{-3}$ \\
 Higher-order SH learning rate & $1.25\times10^{-4}$ & $1.25\times10^{-4}$ \\
 Densification gradient threshold & $4.0\times10^{-4}$ & $2.0\times10^{-4}$ \\
 \bottomrule
 \end{tabular}
\end{table}

Adaptive densification runs every 100 iterations between iterations
500 and 15,000, cloning or splitting primitives according to their
projected gradients and spatial scales. Primitives with opacity
below 0.005 are pruned. Opacity is reset every 3,000 iterations
during this stage, with an additional reset at iteration 500 for
the white background.
\FloatBarrier

\subsection{Landmark selection}
\label{app:map_selection}

Algorithm~\ref{alg:map_selection} selects regions by the quality of
their retrieved and decoded correspondences. Let $\Oset_i^{\mathrm{fit}}$
denote region $i$'s observations in the fitting views. Its effective
observation count is
\begin{equation}
 s_i^{\mathrm{eff}}=
 \frac{\bigl(\sum_{(v,k)\in\Oset_i^{\mathrm{fit}}}w_{ivk}\bigr)^2}
 {\sum_{(v,k)\in\Oset_i^{\mathrm{fit}}}w_{ivk}^{2}}.
 \label{eq:effective_observation_count}
\end{equation}
Eligible candidates have at least $n_{\mathrm{obs}}$ observations from
$n_{\mathrm{view}}$ views and an effective observation count greater than
$s_{\min}$. The spatial sampler in Algorithm~\ref{alg:spatial_selection}
ranks candidates within neighborhoods to maintain scene coverage. Here
$\mathrm{views}(\Oset_i^{\mathrm{fit}})$ returns the distinct view indices
represented in the observations, and $\mathcal E$ denotes eligible
Gaussian indices. We extract up to $M$ keypoints per image, form a pool
of up to $C$ candidate landmarks, and select $N$ landmarks. The map
$\mathcal M$ stores the geometry, descriptor, and coordinate function
for each selected index in $\mathcal L$.

For the spatial sampler, $\mathcal G'$ is the input index set, $n$ is
the requested count, and $S_i$ is the ranking score for Gaussian $i$.
We draw neighborhood anchors $\mathcal A$ uniformly without replacement.
For anchor $a$, $\mathcal N_a$ contains the indices of the
$k_{\mathrm n}$ nearest candidate centers to that anchor, with already
selected indices removed. In the final selection, $S_i$ ranks $Q_i$, breaking ties by
$s_i^{\mathrm{eff}}$. The arrays $S$, $Q$, and $s^{\mathrm{eff}}$ collect
these values over the input candidates.

\paragraph{Fitting and scoring views.}
We divide mapping views into fitting and scoring sets to evaluate
candidates before final landmark selection. We sort mapping images
by filename and assign the first 20 views in each consecutive block
of 100 to scoring, using the remaining 80 for fitting. The final
incomplete block follows the same rule, giving an approximately
80:20 fitting/scoring split. We initially compute effective observation
counts, identity descriptors, and coordinate functions from the fitting
views. The scoring views then evaluate correspondence quality for
landmark selection. Finally, we refit the selected descriptors and
coordinate functions using all mapping views.

\paragraph{Candidate selection settings.}
We require candidates to be observed across multiple views, setting
$n_{\mathrm{obs}}=8$, $n_{\mathrm{view}}=8$, and $s_{\min}=4$ and retaining
Gaussians whose effective observation count exceeds $s_{\min}$. The
candidate pool contains up to $C=40{,}000$ Gaussians; when fewer are
eligible, we use all of them. Both spatial sampling stages use
$k_{\mathrm n}=32$ neighbors. We retain $N=20{,}000$ landmarks and extract
up to $M=2{,}048$ keypoints per mapping, scoring, or query image.

\begin{algorithm}[H]
\caption{Retrieval and coordinate quality for Gaussian map selection}
\label{alg:map_selection}
\small
\begin{algorithmic}[1]
\Require Gaussians $\Gset$; mapping images $\mathcal V$ and cameras;
encoder $\phi$; split $\mathcal V_{\mathrm{fit}},\mathcal V_{\mathrm{score}}$;
keypoint limit $M$; candidate limit $C$; landmark count $N$;
parameters $\tau,\rho,\lambda,\sigma,\kappa,\eta_{\mathrm{sim}}$;
observation thresholds $n_{\mathrm{obs}},n_{\mathrm{view}},s_{\min}$; neighbors $k_{\mathrm n}$
\Ensure Regional map $\mathcal M=\{(\vect\mu_i,\mat H_i,\vect c_i,\mathcal{F}_i):i\in\mathcal L\}$
\State $\{\Oset_i\}\gets\Call{RegionalObservations}{\Gset,\mathcal V,\phi,M,\tau,\rho}$
\State $\mathcal E\gets\{i:|\Oset_i^{\mathrm{fit}}|\ge n_{\mathrm{obs}},\ |\mathrm{views}(\Oset_i^{\mathrm{fit}})|\ge n_{\mathrm{view}},\ s_i^{\mathrm{eff}}>s_{\min}\}$
\State $\mathcal C\gets\Call{SpatialSelect}{\mathcal E,s^{\mathrm{eff}},C,k_{\mathrm n}}$
\State Fit $\{\vect c_i,\mathcal{F}_i\}_{i\in\mathcal C}$ on $\mathcal V_{\mathrm{fit}}$ using Eqs.~\eqref{eq:identity_descriptor}-\eqref{eq:continuous_position}
\For{$v\in\mathcal V_{\mathrm{score}}$}
  \State $\mathcal A_{iv}\gets\{k:(v,k)\in\Oset_i\}$, $\mathcal B_{iv}\gets\varnothing$, $g_{iv}\gets0$ for all $i\in\mathcal C$
  \For{each keypoint $(\vect u_{vk},\vect d_{vk})$ in view $v$}
    \State $i^*\gets\argmaxop_{i\in\mathcal C}\vect d_{vk}\trans\vect c_i$
    \If{$\vect d_{vk}\trans\vect c_{i^*}>\eta_{\mathrm{sim}}$}
      \State $\mathcal B_{i^*v}\gets\mathcal B_{i^*v}\cup\{k\}$
      \State $\vect x\gets \mathcal{F}_{i^*}(\vect d_{vk})$; $e\gets\|\pi_v(\vect x)-\vect u_{vk}\|_2$
      \If{$k\in\mathcal A_{i^*v}$ and $\vect x$ has finite projection and positive depth}
        \State $g_{i^*v}\gets g_{i^*v}+\exp(-e^2/(2\sigma^2))$
      \EndIf
    \EndIf
  \EndFor
  \State $r_{iv}\gets2g_{iv}/(|\mathcal A_{iv}|+|\mathcal B_{iv}|)$ for every nonempty region-view pair
\EndFor
\State $\mathcal V_i\gets\{v:|\mathcal A_{iv}|+|\mathcal B_{iv}|>0\}$; $r_0\gets\mathrm{mean}\{r_{iv}:i\in\mathcal C,\ v\in\mathcal V_i\}$
\State $Q_i\gets(\sum_{v\in\mathcal V_i}r_{iv}+\kappa r_0)/(|\mathcal V_i|+\kappa)$; use $r_0$ if the denominator is zero
\State $S\gets\Call{Rank}{Q,s^{\mathrm{eff}}}$
\State $\mathcal L\gets\Call{SpatialSelect}{\mathcal C,S,N,k_{\mathrm n}}$
\State Refit $\{\vect c_i,\mathcal{F}_i\}_{i\in\mathcal L}$ using all observations $\Oset_i$
\State \Return $\{(\vect\mu_i,\mat H_i,\vect c_i,\mathcal{F}_i):i\in\mathcal L\}$
\end{algorithmic}
\end{algorithm}

\begin{algorithm}[H]
\caption{Spatially distributed landmark selection}
\label{alg:spatial_selection}
\small
\begin{algorithmic}[1]
\Require Gaussian indices $\mathcal G'$ and centers; scores $S$; landmark count $n$; neighbors $k_{\mathrm n}$
\Ensure Selected indices $\mathcal L$
\State $n\gets\min(n,|\mathcal G'|)$; $\mathcal L\gets\varnothing$
\State $\mathcal A\gets\Call{UniformSample}{\mathcal G',n}$
\For{$a\in\mathcal A$}
  \State $\mathcal N_a\gets\Call{kNN}{\vect\mu_a,\{\vect\mu_i:i\in\mathcal G'\},k_{\mathrm n}}\setminus\mathcal L$
  \If{$\mathcal N_a\ne\varnothing$}
    \State $i^*\gets\argmaxop_{i\in\mathcal N_a}S_i$; $\mathcal L\gets\mathcal L\cup\{i^*\}$
  \EndIf
\EndFor
\State Add the $n-|\mathcal L|$ highest-scoring indices in $\mathcal G'\setminus\mathcal L$ to $\mathcal L$
\State \Return $\mathcal L$
\end{algorithmic}
\end{algorithm}

\textsc{RegionalObservations} extracts up to $M$ descriptors per mapping image,
computes Gaussian rendering contributions, and retains the associations
defined in Section~\ref{sec:region_identity}.
\textsc{Rank} orders candidates by quality, then by effective observation
count, using candidate order for exact ties.
Algorithm~\ref{alg:spatial_selection} uses Euclidean distance between
Gaussian centers and returns distinct indices. In
Algorithm~\ref{alg:map_selection}, $i^*$ is the retrieved candidate,
$\vect x$ its predicted point, and $e$ its reprojection error; in
Algorithm~\ref{alg:spatial_selection}, $i^*$ is the highest-ranked
remaining neighbor.

\subsection{Mean-preserving compression}
\label{app:compact_predictor}

We store each row of $\mat A_i$ as signed $b_{\mathrm q}$-bit integers
with a separate scale. For row index $r\in\{1,2,3\}$ and column
index $h\in\{1,\ldots,d_{\mathrm c}\}$, define
\begin{equation}
 q_{\max}=2^{b_{\mathrm q}-1}-1,\qquad
 \gamma_{ir}=\frac{\max_h|A_{irh}|}{q_{\max}},\qquad
 \widehat A_{irh}=\gamma_{ir}\operatorname{round}(A_{irh}/\gamma_{ir}).
 \label{eq:row_quantization}
\end{equation}
Here $A_{irh}$ and $\widehat A_{irh}$ are entries of $\mat A_i$ and
$\widehat{\mat A}_i$, respectively, $q_{\max}$ is the largest positive
quantized value, $\gamma_{ir}$ is the row scale, and
$\operatorname{round}$ rounds to the nearest integer. An all-zero row
is stored as zeros. To preserve the decoder's prediction at the weighted descriptor mean
$\bar{\vect d}_i$, we correct the intercept after projection and
quantization. With dequantized coefficients $\widehat{\mat A}_i$,
the compact decoder is
\begin{equation}
 \widetilde{\vect b}_i=
 \vect b_i+\mat L_i\bar{\vect d}_i-
 \widehat{\mat A}_i\mat P\trans\bar{\vect d}_i,
 \qquad
 \widetilde{\mathcal{F}}_i(\vect q)=\vect\mu_i+
 \mat H_i\Pi_\rho(\widehat{\mat A}_i\mat P\trans\vect q+\widetilde{\vect b}_i).
 \label{eq:compact_predictor}
\end{equation}
Substituting $\vect q=\bar{\vect d}_i$ gives
$\widehat{\mat A}_i\mat P\trans\bar{\vect d}_i+
\widetilde{\vect b}_i=\mat L_i\bar{\vect d}_i+\vect b_i$.
This identity aligns the compact and full predictors at the weighted
descriptor mean before the final storage conversion. Compression
therefore changes the query-dependent displacement around that mean.

\subsection{Localization settings}
\label{app:localization_settings}

\paragraph{Direct matching.}
For each query descriptor, we retrieve the most similar Gaussian and
retain matches with positive similarity scores to establish 2D-3D
correspondences. We use $\eta_{\mathrm{sim}}=0$ in both mapping-view
scoring and query localization. Tiny-ReCoLoc uses the unnormalized
projected inner products with the same threshold.

\paragraph{Pose estimation.}
We estimate the camera pose using PoseLib RANSAC-PnP. The reprojection threshold is 12 pixels and the
confidence is 0.99999, with 1,000 to 100,000 RANSAC iterations.
A refinement iteration updates the pose only when sufficient matches
and PnP inliers are available; otherwise, it retains the previous
estimate.

\FloatBarrier

\subsection{Closed-form coordinate fitting}
\label{app:ridge_solution}

Let $\delta\vect d_{ivk}=\vect d_{vk}-\bar{\vect d}_i$ and
$\delta\vect\xi_{ivk}=\vect\xi_{ivk}-\bar{\vect\xi}_i$.
The normal equations for Eq.~\eqref{eq:coordinate_fit} yield
$\vect b_i=\bar{\vect\xi}_i-\mat L_i\bar{\vect d}_i$ and
\begin{equation*}
\mat L_i=\left(\sum_{(v,k)\in\Oset_i}\bar w_{ivk}\,
\delta\vect\xi_{ivk}\delta\vect d_{ivk}\trans\right)
\left(\sum_{(v,k)\in\Oset_i}\bar w_{ivk}\,
\delta\vect d_{ivk}\delta\vect d_{ivk}\trans+\lambda\mat I_D\right)^{-1}.
\end{equation*}
Here, $\mat I_D$ is the $D\times D$ identity matrix, and $\lambda>0$
ensures invertibility.

\clearpage
\section{Parameter and Compression Analysis}
\label{app:design_analysis}

\subsection{Parameter sensitivity}
\label{app:parameter_analysis}

We study five choices in landmark fitting and selection on Cambridge
Landmarks. Each comparison varies one factor from the default
configuration and constructs a new map of 20,000 landmarks.
Table~\ref{tab:cambridge_parameters} reports recall at 15\,cm/$5^\circ$,
averaged over the five scenes.

\begin{table}[!htbp]
\centering
\caption{\textbf{Parameter analysis on Cambridge Landmarks.} Recall (\%) at 15\,cm/$5^\circ$ is averaged over five scenes. Each sub-table varies one factor from the default configuration (\colorbox{black!7}{gray}); the best result in each sub-table is bold.}
\footnotesize
\setlength{\tabcolsep}{3pt}
\renewcommand{\arraystretch}{1.08}
\begin{minipage}[t]{0.19\linewidth}
\vspace{0pt}\centering
\begin{tabular}{@{}lc@{}}
\toprule
$\lambda$ & [15/5] $\uparrow$ \\
\midrule
\rowcolor{black!7}
0.001 & \textbf{81.78} \\
0.01 & 80.01 \\
0.1 & 77.53 \\
\bottomrule
\end{tabular}\par
\vspace{1.08\baselineskip}
\vspace{3pt}
\textbf{(a) Ridge\\regularization.}
\end{minipage}%
\hfill%
\begin{minipage}[t]{0.19\linewidth}
\vspace{0pt}\centering
\begin{tabular}{@{}lc@{}}
\toprule
$\sigma$ (px) & [15/5] $\uparrow$ \\
\midrule
2.5 & 81.65 \\
\rowcolor{black!7}
5 & \textbf{81.78} \\
10 & 81.42 \\
\bottomrule
\end{tabular}\par
\vspace{1.08\baselineskip}
\vspace{3pt}
\textbf{(b) Reprojection\\scale.}
\end{minipage}%
\hfill%
\begin{minipage}[t]{0.19\linewidth}
\vspace{0pt}\centering
\begin{tabular}{@{}lc@{}}
\toprule
Strategy & [15/5] $\uparrow$ \\
\midrule
Obs. count & 80.37 \\
Retrieval & 80.70 \\
Coordinate & 80.59 \\
\rowcolor{black!7}
Joint & \textbf{81.78} \\
\bottomrule
\end{tabular}\par
\vspace{3pt}
\textbf{(c) Map\\selection.}
\end{minipage}%
\hfill%
\begin{minipage}[t]{0.19\linewidth}
\vspace{0pt}\centering
\begin{tabular}{@{}lc@{}}
\toprule
$\tau$ & [15/5] $\uparrow$ \\
\midrule
0.01 & 80.59 \\
\rowcolor{black!7}
0.05 & \textbf{81.78} \\
0.1 & 81.57 \\
\bottomrule
\end{tabular}\par
\vspace{1.08\baselineskip}
\vspace{3pt}
\textbf{(d) Contribution\\threshold.}
\end{minipage}%
\hfill%
\begin{minipage}[t]{0.19\linewidth}
\vspace{0pt}\centering
\begin{tabular}{@{}lc@{}}
\toprule
$\kappa$ & [15/5] $\uparrow$ \\
\midrule
0 & 81.43 \\
\rowcolor{black!7}
4 & \textbf{81.78} \\
8 & 81.47 \\
\bottomrule
\end{tabular}\par
\vspace{1.08\baselineskip}
\vspace{3pt}
\textbf{(e) Prior\\strength.}
\end{minipage}%
\label{tab:cambridge_parameters}
\label{tab:cambridge_final_parameters}
\end{table}

\paragraph{Strength of the coordinate correction.}
The ridge coefficient $\lambda$ controls the magnitude of the
query-dependent term in Eq.~\eqref{eq:continuous_position}. Increasing
it suppresses variation around the regional mean coordinate. Recall
falls from 81.78\% to 77.53\% as $\lambda$ increases from $10^{-3}$
to $10^{-1}$, favoring a decoder that retains more of this variation.
This agrees with the coordinate comparison in
Table~\ref{tab:coordinate_prediction}, where query-conditioned
coordinates outperform regional means.

\paragraph{Information used for landmark selection.}
We compare landmark selection by effective observation count, retrieval quality,
coordinate accuracy, and the joint criterion. In
Table~\ref{tab:cambridge_parameters}(c), retrieval and coordinate scores
each improve on selection by effective observation count. Combining the two
raises recall to 81.78\%, exceeding the three alternatives by 1.41,
1.08, and 1.19 percentage points, respectively. Retrieval quality and
coordinate accuracy therefore guide selection toward complementary
properties: reliable region matching and accurate point prediction.
The resulting maps improve localization with the same number of landmarks.

\paragraph{Strength of pixel-Gaussian associations.}
The contribution threshold $\tau$ controls which observations enter
the descriptor and decoder fits. A lower threshold admits more weak
associations, while a higher threshold restricts the observations to
stronger contributors. The intermediate value $\tau=0.05$ reaches
81.78\% recall, compared with 80.59\% at 0.01 and 81.57\% at 0.1.
These results favor balancing observation coverage with association
strength when constructing a regional landmark.

\paragraph{Tolerance and smoothing of the selection score.}
The scale $\sigma$ sets how strongly reprojection errors reduce a
region's score; $\kappa$ regularizes scores estimated from few views
toward the shared prior. Recall varies by 0.36 percentage points
across the three reprojection scales and by 0.35 points across prior strengths,
so selection is robust to both parameters around the defaults of
$\sigma=5$ pixels and $\kappa=4$. Smoothing with $\kappa=4$, which
stabilizes the scores of sparsely observed candidates, improves recall
by 0.35 points over the unsmoothed estimate ($\kappa=0$).
{
\paragraph{Ridge strength with fixed landmarks.}
Table~\ref{tab:cambridge_parameters}(a) reselects the landmarks for
each $\lambda$. To separate the decoder from landmark selection, we keep
the default 20,000 landmarks and refit the 256-dimensional decoders
with larger $\lambda$ on all three datasets. As shown in
Table~\ref{tab:ridge_fixed}, strict recall decreases monotonically as
$\lambda$ grows from $10^{-3}$ to $1$, falling from 68.33\% to 58.54\%
on 7-Scenes, from 94.94\% to 93.18\% on 12-Scenes, and from 81.78\% to
75.77\% on Cambridge. Tiny-ReCoLoc instead stays within 0.75 points
of the full model. The two forms of regularization
act differently. Ridge shrinks all coefficients of $\mat L_i$,
including the query-dependent term of
Eq.~\eqref{eq:continuous_position}, whereas the shared basis of
Eq.~\eqref{eq:shared_basis} restricts $\mat L_i$ to directions
common to the landmarks and keeps the query-dependent displacement.

\begin{table}[!htbp]
\centering
\caption{\textbf{Ridge strength with fixed landmarks.} Strict recall (\%) of the 256-dimensional decoders refitted on the default 20,000 landmarks. The default is shaded.}
\label{tab:ridge_fixed}
\footnotesize\setlength{\tabcolsep}{8pt}
\begin{tabular}{lcccc}
\toprule
$\lambda$ & \cellcolor{black!7}0.001 & 0.01 & 0.1 & 1 \\
\midrule
7-Scenes & \cellcolor{black!7}\textbf{68.33} & 64.66 & 60.49 & 58.54 \\
12-Scenes & \cellcolor{black!7}\textbf{94.94} & 94.29 & 93.33 & 93.18 \\
Cambridge & \cellcolor{black!7}\textbf{81.78} & 79.36 & 77.17 & 75.77 \\
\bottomrule
\end{tabular}
\end{table}

\paragraph{Form of the selection score.}
Eq.~\eqref{eq:region_view_quality} is a soft Dice coefficient that
measures retrieval and coordinate quality jointly, and
Eq.~\eqref{eq:region_quality} shrinks the per-region average toward the
global mean $r_0$. We compare this score with five alternatives on
7-Scenes and Cambridge. Let $a=|\mathcal A_{iv}|$,
$b=|\mathcal B_{iv}|$, and let $h$ count the keypoints in
$\mathcal A_{iv}\cap\mathcal B_{iv}$ whose reprojection error is below
5 pixels. Precision and Recall normalize $g_{iv}$ by $b$ and $a$,
respectively. Hard count uses $h$ without normalization, Hard Dice
uses $2h/(a+b)$, and Dice without reprojection uses
$2|\mathcal A_{iv}\cap\mathcal B_{iv}|/(a+b)$. All rules share the
smoothing of Eq.~\eqref{eq:region_quality}, and each reselects the
20,000 landmarks.

As shown in Table~\ref{tab:scoring_rules}, the soft Dice score achieves
the highest recall on both datasets. Removing the reprojection term
lowers recall by 1.17 and 1.08 percentage points. On Cambridge, this
rule coincides with the retrieval strategy of
Table~\ref{tab:cambridge_parameters}(c). One-sided normalization lowers
recall by 0.64 to 0.85 points, removing the normalization by 1.42 and
1.56 points, and replacing the soft reprojection weight with a hard
threshold by about 0.25 points. Both the coordinate term and the
symmetric normalization of Eq.~\eqref{eq:region_view_quality}
therefore contribute to landmark selection.

\begin{table}[!htbp]
\centering
\caption{\textbf{Selection scores.} Strict recall (\%) with landmarks reselected by each rule.}
\label{tab:scoring_rules}
\footnotesize\setlength{\tabcolsep}{6pt}
\begin{tabular}{lcccccc}
\toprule
Dataset & \cellcolor{black!7}Dice (Eq.~\ref{eq:region_view_quality}) & Precision & Recall & Hard count & Hard Dice & Dice w/o reproj. \\
\midrule
7-Scenes & \cellcolor{black!7}\textbf{68.33} & 67.62 & 67.48 & 66.91 & 68.07 & 67.16 \\
Cambridge & \cellcolor{black!7}\textbf{81.78} & 81.14 & 80.96 & 80.22 & 81.53 & 80.70 \\
\bottomrule
\end{tabular}
\end{table}
}

\FloatBarrier

\subsection{Regional coordinate representations}
\label{app:coordinate_models}

We compare the affine decoder with regional nearest-neighbor retrieval
and prototype interpolation on Cambridge Landmarks to examine how
coordinate representation affects localization. For each
observation-selected or joint-selected map, the alternatives share
observations, identity descriptors, Top-1 matches, and PnP settings;
they differ in the coordinate output within the retrieved Gaussian.

\paragraph{Regional retrieval and interpolation.}
The observation nearest-neighbor baseline retains all associated
feature-coordinate pairs and returns the coordinate whose descriptor
is most similar to the query. The prototype baselines summarize these
observations with $K$ feature-coordinate pairs per Gaussian, where
$K$ is the prototype count. We obtain feature prototypes by
contribution-weighted spherical clustering into $K$ groups and compute each coordinate
as the weighted mean of its assigned targets. Nearest-prototype
retrieval returns one coordinate; prototype interpolation combines
them using softmax weights on query-prototype cosine similarities.
We select its temperature from $\{0.02,0.05,0.1,0.2,0.5\}$ using
mapping views reserved for validation, then refit on all mapping views.
All predictions use the same local coordinate bound. Storage includes
the identity descriptors, Gaussian geometry, and coordinate model;
feature-coordinate pairs and affine coefficients use FP16.

\begin{table}[!htbp]
\centering
\caption{\textbf{Coordinate representations and map storage on Cambridge Landmarks.} Each map contains 20,000 landmarks. Recall is measured at 15\,cm/$5^\circ$; errors are scene-median translation/rotation errors (cm/$^\circ$). All entries are averaged over five scenes. $K$ denotes the number of prototypes per Gaussian.}
\label{tab:coordinate_models}
\small
\setlength{\tabcolsep}{3pt}
\renewcommand{\arraystretch}{1.10}
\fitnative{%
\begin{tabular}{lcccccc}
\toprule
\multicolumn{1}{l}{\multirow{2}{*}[-0.6ex]{Coordinate output}} & \multicolumn{3}{c}{Observation-selected} & \multicolumn{3}{c}{Joint-selected} \\
\cmidrule(lr){2-4}\cmidrule(lr){5-7}
 & Map [MiB] & Recall $\uparrow$ & Error $\downarrow$ & Map [MiB] & Recall $\uparrow$ & Error $\downarrow$ \\
\midrule
Observation nearest neighbor & 1,013.08 & \textbf{80.91} & \textbf{6.3/0.11} & 771.35 & 81.48 & \textbf{6.0/0.11} \\
Nearest prototype, $K=2$ & 40.42 & 74.32 & 8.0/0.13 & 40.42 & 75.87 & 7.6/0.13 \\
Prototype interpolation, $K=2$ & 40.42 & 74.51 & 8.1/0.13 & 40.42 & 76.14 & 7.6/0.13 \\
Nearest prototype, $K=3$ & 50.32 & 74.83 & 8.1/0.13 & 50.32 & 75.59 & 7.7/0.13 \\
Prototype interpolation, $K=3$ & 50.32 & 74.82 & 8.2/0.13 & 50.32 & 76.01 & 7.7/0.13 \\
Nearest prototype, $K=4$ & 60.22 & 75.06 & 8.0/0.13 & 60.22 & 76.19 & 7.5/0.13 \\
Prototype interpolation, $K=4$ & 60.22 & 75.34 & 7.9/0.13 & 60.22 & 75.89 & 7.5/0.12 \\
Nearest prototype, $K=8$ & 99.81 & 76.67 & 7.3/0.12 & 99.81 & 77.39 & 7.1/0.12 \\
Prototype interpolation, $K=8$ & 99.81 & 76.47 & 7.6/0.12 & 99.81 & 77.35 & 7.4/0.12 \\
\rowcolor{methodrow}
\textbf{ReCoLoc} & 50.03 & 80.37 & 6.6/0.12 & 50.03 & \textbf{81.78} & 6.3/\textbf{0.11} \\
\bottomrule
\end{tabular}}
\end{table}

\paragraph{Accuracy and storage.}
As shown in Table~\ref{tab:coordinate_models}, at nearly the same storage as
ReCoLoc (50.32 versus 50.03\,MiB), three-prototype retrieval and
interpolation reach 75.59\% and 76.01\% strict recall on joint-selected
maps, compared with 81.78\% for the affine decoder. Increasing to eight prototypes
nearly doubles storage to 99.81\,MiB, while the decoder still achieves
higher recall and lower translation error. These advantages also hold
on observation-selected maps.

Retaining every observation lowers the translation error on
joint-selected maps from 6.3\,cm to 6.0\,cm, but requires 771.35\,MiB,
15 times the storage of ReCoLoc, for similar strict recall (81.48\%
versus 81.78\%). On observation-selected maps, it achieves 80.91\%
recall versus 80.37\% for ReCoLoc at 1,013.08\,MiB. The affine decoder
uses substantially less storage than observation retrieval and achieves
higher recall than the prototype methods.

{
\subsection{Region definitions and coordinate targets}
\label{app:region_partitions}

ReCoLoc combines three choices, namely Gaussians as regions, rendering
contributions for keypoint association, and maximum-density points as
coordinate targets. To examine each choice, we keep the features,
identity aggregation, affine decoder, ridge coefficient, and requested
landmark count $N$ unchanged and vary the region definition, the
association, and the target.

\paragraph{Region definition.}
We compare Gaussian regions with uniform voxels and with k-means
clusters of Gaussian centers. Voxels and clusters have no rendering
contributions, so these variants associate keypoints with regions by
back-projecting the 3DGS rendered depth. Under this depth-based
association, Table~\ref{tab:region_partitions} shows that Gaussian
regions exceed uniform voxels by 15.10, 3.66, and 12.94 percentage
points on 7-Scenes, 12-Scenes, and Cambridge, and k-means clusters by
2.59, 2.11, and 4.06 points. The anisotropic shapes of Gaussians follow
the reconstructed scene structure, which benefits regional coordinate
prediction.

\begin{table}[!htbp]
\centering
\caption{\textbf{Region definitions, keypoint association, and coordinate targets.} Strict recall (\%).}
\label{tab:region_partitions}
\small\setlength{\tabcolsep}{4pt}
\fitnative{\begin{tabular}{lllccc}
\toprule
Region & Keypoint association & Coordinate target & 7-Scenes & 12-Scenes & Cambridge \\
\midrule
Uniform voxels & Rendered depth & Rendered depth & 22.90 & 54.05 & 62.60 \\
k-means of Gaussian centers & Rendered depth & Rendered depth & 35.41 & 55.60 & 71.48 \\
Gaussian & Rendered depth & Rendered depth & 38.00 & 57.71 & 75.54 \\
Gaussian & Rendering contribution & Rendered depth & 41.68 & 61.46 & 77.64 \\
Gaussian & Rendering contribution & SfM track point & 64.25 & 94.72 & 77.87 \\
\rowcolor{methodrow}
\textbf{Gaussian (ReCoLoc)} & Rendering contribution & Maximum density & \textbf{68.33} & \textbf{94.94} & \textbf{81.78} \\
\bottomrule
\end{tabular}}
\end{table}

We further compare the partitions at equal landmark count on two scenes
per dataset, where all variants also share the same map size in a scene. As shown in
Table~\ref{tab:region_equal_count}, under the same depth-based
association, Gaussian regions exceed uniform voxels by 3.88 to 29.53
percentage points and k-means clusters by 1.12 to 5.82 points in all
six scenes, and ReCoLoc is the best in every scene.

\begin{table}[!htbp]
\centering
\caption{\textbf{Region definitions with equal landmark count.} Strict recall (\%) on two scenes per dataset. All variants use the same number of landmarks and the same map size in a scene. Association and target follow Table~\ref{tab:region_partitions}.}
\label{tab:region_equal_count}
\small\setlength{\tabcolsep}{4pt}
\fitnative{\begin{tabular}{llcccccc}
\toprule
\multirow{2}{*}[-0.6ex]{Region} & \multirow{2}{*}[-0.6ex]{Association / target} & \multicolumn{2}{c}{7-Scenes} & \multicolumn{2}{c}{12-Scenes} & \multicolumn{2}{c}{Cambridge} \\
\cmidrule(lr){3-4}\cmidrule(lr){5-6}\cmidrule(lr){7-8}
 & & Heads & Office & Apt.\,1 Kitchen & Gates362 & King\textquotesingle s College & Shop Facade \\
\midrule
\multicolumn{2}{l}{Landmarks per scene} & 5,737 & 13,133 & 6,639 & 12,827 & 7,564 & 1,785 \\
\midrule
Uniform voxels & Depth / depth & 51.00 & 14.48 & 66.95 & 39.90 & 72.01 & 89.32 \\
k-means of Gaussian centers & Depth / depth & 56.00 & 24.83 & 71.15 & 63.73 & 74.93 & 87.38 \\
Gaussian & Depth / depth & 59.20 & 28.03 & 72.27 & 69.43 & 76.09 & 93.20 \\
Gaussian & Contribution / depth & 63.10 & 30.18 & 83.75 & 75.65 & 74.05 & 90.29 \\
\rowcolor{methodrow}
\textbf{Gaussian (ReCoLoc)} & Contribution / max.\ density & \textbf{88.60} & \textbf{58.58} & \textbf{99.72} & \textbf{97.41} & \textbf{80.17} & \textbf{94.17} \\
\bottomrule
\end{tabular}}
\end{table}

\paragraph{Keypoint association and coordinate target.}
Rendering contributions and the maximum-density target follow directly
from each Gaussian's rendering weight and density, which voxels and
clusters lack. With Gaussian regions, replacing the depth-based
association by rendering contributions raises recall from 38.00\%,
57.71\%, and 75.54\% to 41.68\%, 61.46\%, and 77.64\%. Replacing the
rendered-depth target, which lies on the rendered surface, by the
maximum-density target further raises it to 68.33\%, 94.94\%, and
81.78\%. The rendered-depth target reaches 46.02\%, 63.68\%, and
77.55\% when it uses the same observations as the maximum-density
target. We also fit the decoders to SfM track points where available. This
target is identical across views and reaches 64.25\%, 94.72\%, and
77.87\%. The maximum-density target, which follows each Gaussian's
own geometry, thus gives the most effective supervision among the
three.

\paragraph{Local regression.}
Query-conditioned regression is effective for every region
definition. Relative to the region center, the decoder improves strict
recall by 8.10 to 40.03 percentage points across the three datasets
for Gaussian regions (Table~\ref{tab:coordinate_prediction}) and by
13.41 to 40.12 points for uniform voxels.
\FloatBarrier
}

\FloatBarrier

\subsection{Map storage and coordinate accuracy}
\label{app:compact_analysis}

\begin{figure}[!htbp]
\centering
\includegraphics[width=\linewidth]{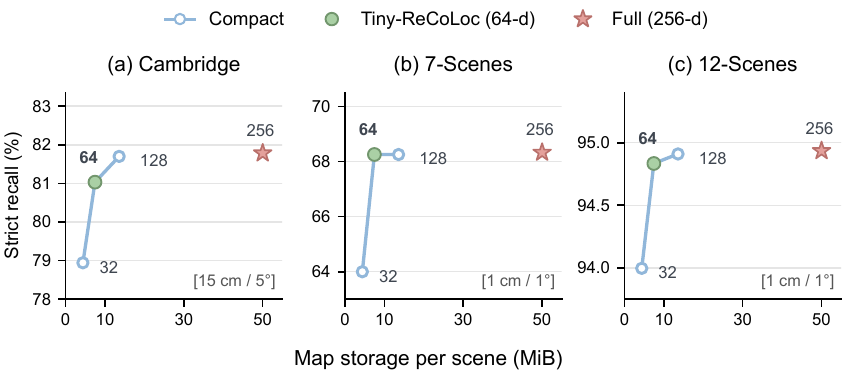}
\caption{\textbf{Map storage and localization accuracy.} Labels indicate
descriptor dimension; the filled circle marks Tiny-ReCoLoc and the star
marks the full model. Strict recall is averaged over scenes.}
\label{fig:compact_dimension}
\end{figure}

\paragraph{Descriptor dimension.}
To examine the storage-accuracy trade-off, we project the same fitted
model to 32, 64, and 128 dimensions, retaining the same 20,000 landmarks.
All variants use 8-bit coordinate coefficients and 16-bit descriptors
and auxiliary parameters; map size includes the shared basis.
As shown in Fig.~\ref{fig:compact_dimension}, 64 dimensions preserve
most of the full model's accuracy at 7.45\,MiB per scene.
Increasing to 128 dimensions nearly doubles the map to 13.59\,MiB but
raises strict recall by at most 0.67 percentage points (on Cambridge).
Reducing to 32 dimensions gives a 4.39\,MiB map, but strict
recall on 7-Scenes falls from 68.25\% to 64.00\%.
We use 64 dimensions to balance map size and accuracy across datasets.

\paragraph{Information used to construct the shared basis.}
\label{app:shared_basis_ablation}
We compare the joint basis in Eq.~\eqref{eq:shared_basis} with an
identity-only basis on 7-Scenes to examine the role of coordinate
prediction in compression. Both 64-dimensional variants use the same
fitted models and compression procedure, occupying 7.45\,MiB per scene.
As shown in Table~\ref{tab:shared_basis_7scenes}, including the decoder
coefficients raises strict recall from 66.86\% to 68.25\% and
correspondence accuracy from 43.54\% to 45.58\%, yielding gains of 1.39 and 2.04
percentage points, respectively. Accounting for coordinate prediction
when constructing the basis therefore improves both correspondence
quality and localization accuracy at the same storage cost.

\begin{table}[H]
\centering
\caption{\textbf{Shared-basis ablation on 7-Scenes.} $R$ is scene-averaged recall (\%) at 1\,cm/$1^\circ$; $C$ is correspondence accuracy (\%) at 5 pixels.}
\label{tab:shared_basis_7scenes}
\small\setlength{\tabcolsep}{12pt}
\settowidth{\recallwidth}{\textbf{00.00}}\addtolength{\recallwidth}{1pt}
\begin{tabular}{lcc}
\toprule
Basis & $R\uparrow$ & $C\uparrow$ \\
\midrule
Identity only & \recallcell{white}{66.86} & \recallcell{white}{43.54} \\
\rowcolor{methodrow}
Joint (Eq.~\eqref{eq:shared_basis}) & \recallcell{methodrow}{\textbf{68.25}} & \recallcell{methodrow}{\textbf{45.58}} \\
\bottomrule
\end{tabular}
\end{table}

{
\paragraph{Compression after fitting versus fitting in the compressed space.}
Tiny-ReCoLoc compresses decoders fitted in the full 256-dimensional
space. An alternative fits identities and decoders directly in 64
dimensions. Specifically, we project all mapping descriptors onto the top-64
eigenvectors of their second-moment matrix and fit with the same
$\lambda=10^{-3}$. Table~\ref{tab:compression_order} compares the
variants at the same 7.45\,MiB. Compression with the joint basis
exceeds direct 64-dimensional fitting by 0.94, 0.96, and 0.82
percentage points on 7-Scenes, 12-Scenes, and Cambridge, and the
identity-only basis by 1.39, 0.92, and 0.32 points. Fitting in the full
space allows each decoder to exploit the complete descriptor, and the
joint basis then preserves the directions that matter for both
retrieval and coordinate prediction, whereas a basis computed before
fitting reflects descriptor statistics alone.

\begin{table}[H]
\centering
\caption{\textbf{Compression after fitting versus direct low-dimensional fitting.} Strict recall (\%). The best 7.45\,MiB variant is bold.}
\label{tab:compression_order}
\small\setlength{\tabcolsep}{8pt}
\begin{tabular}{lcccc}
\toprule
Variant & Map [MiB] & 7-Scenes & 12-Scenes & Cambridge \\
\midrule
Full, 256-d & 50.03 & 68.33 & 94.94 & 81.78 \\
\midrule
Direct 64-d fitting & 7.45 & 67.31 & 93.87 & 80.21 \\
Compressed, identity-only basis & 7.45 & 66.86 & 93.91 & 80.71 \\
\rowcolor{methodrow}
\textbf{Compressed, joint basis (Tiny-ReCoLoc)} & 7.45 & \textbf{68.25} & \textbf{94.83} & \textbf{81.03} \\
\bottomrule
\end{tabular}
\end{table}
}

\FloatBarrier

\FloatBarrier

\clearpage
\section{Descriptor and Coordinate Analysis}
\label{app:descriptor_analysis}

\subsection{Alternative local features}
\label{app:local_features}

To evaluate compatibility with different feature extractors, we replace
SuperPoint with XFeat~\citep{potje2024xfeat} and
R2D2~\citep{revaud2019r2d2} on all three datasets. Each extracts up to
2,048 keypoints per image, with 64- and 128-dimensional descriptors,
respectively. We rebuild both identities and decoders from these features.

Table~\ref{tab:local_features} shows that R2D2 improves Cambridge recall and
reduces the average median translation error to 6.0\,cm, while
SuperPoint gives the highest strict recall indoors. Compared with
the results in Table~\ref{tab:recall}, ReCoLoc without refinement exceeds the
strict recall of STDLoc, ULF-Loc, and SplitGS-Loc without refinement on all three
datasets with each of the three features.

\begin{table}[H]
\centering
\caption{\textbf{Local feature replacement.} Scene-averaged median errors (cm/$^\circ$) and recall (\%) at the listed thresholds.}
\label{tab:local_features}
\small\setlength{\tabcolsep}{8pt}
\settowidth{\translationwidth}{\textbf{0.00}}\addtolength{\translationwidth}{1pt}\settowidth{\rotationwidth}{\textbf{0.00}}\addtolength{\rotationwidth}{1pt}\settowidth{\recallwidth}{\textbf{00.00}}\addtolength{\recallwidth}{1pt}
\begin{tabular}{lcccc}
\toprule
Local features & Error$\downarrow$ & \multicolumn{3}{c}{Recall (\%)$\uparrow$} \\
\midrule
\multicolumn{2}{l}{\textit{Cambridge}} & [15/5] & [25/5] & [50/5] \\
\rowcolor{methodrow}
SuperPoint & \metricpair{methodrow}{6.3}{methodrow}{\textbf{0.11}} & \recallcell{methodrow}{81.78} & \recallcell{methodrow}{89.83} & \recallcell{methodrow}{95.97} \\
\rowcolor{methodrow}
XFeat & \metricpair{methodrow}{7.2}{methodrow}{0.13} & \recallcell{methodrow}{78.11} & \recallcell{methodrow}{88.33} & \recallcell{methodrow}{95.80} \\
\rowcolor{methodrow}
R2D2 & \metricpair{methodrow}{\textbf{6.0}}{methodrow}{0.12} & \recallcell{methodrow}{\textbf{82.87}} & \recallcell{methodrow}{\textbf{91.01}} & \recallcell{methodrow}{\textbf{96.41}} \\
\midrule
\multicolumn{2}{l}{\textit{7-Scenes}} & [1/1] & [2/2] & [5/5] \\
\rowcolor{methodrow}
SuperPoint & \metricpair{methodrow}{\textbf{0.78}}{methodrow}{\textbf{0.22}} & \recallcell{methodrow}{\textbf{68.33}} & \recallcell{methodrow}{\textbf{92.16}} & \recallcell{methodrow}{\textbf{99.11}} \\
\rowcolor{methodrow}
XFeat & \metricpair{methodrow}{0.90}{methodrow}{0.28} & \recallcell{methodrow}{63.10} & \recallcell{methodrow}{86.89} & \recallcell{methodrow}{97.00} \\
\rowcolor{methodrow}
R2D2 & \metricpair{methodrow}{0.81}{methodrow}{0.24} & \recallcell{methodrow}{67.37} & \recallcell{methodrow}{89.12} & \recallcell{methodrow}{98.80} \\
\midrule
\multicolumn{2}{l}{\textit{12-Scenes}} & [1/1] & [2/2] & [5/5] \\
\rowcolor{methodrow}
SuperPoint & \metricpair{methodrow}{\textbf{0.33}}{methodrow}{\textbf{0.14}} & \recallcell{methodrow}{\textbf{94.94}} & \recallcell{methodrow}{99.25} & \recallcell{methodrow}{99.74} \\
\rowcolor{methodrow}
XFeat & \metricpair{methodrow}{0.38}{methodrow}{0.16} & \recallcell{methodrow}{93.15} & \recallcell{methodrow}{99.21} & \recallcell{methodrow}{\textbf{99.98}} \\
\rowcolor{methodrow}
R2D2 & \metricpair{methodrow}{\textbf{0.33}}{methodrow}{\textbf{0.14}} & \recallcell{methodrow}{94.85} & \recallcell{methodrow}{\textbf{99.36}} & \recallcell{methodrow}{99.74} \\
\bottomrule
\end{tabular}
\end{table}

\FloatBarrier

\subsection{Coordinate decoding with ULF-Loc descriptors}
\label{app:ulf_coordinate}

To examine coordinate prediction with another retrieval rule, we
construct ULF-Loc descriptors on an observation-selected map. We
compare Gaussian centers, contribution-weighted means, and decoded
coordinates using the same observations and Top-1 matches.

As shown in Table~\ref{tab:ulf_coordinate}, the regional mean improves strict
recall over the center on Cambridge but reduces it indoors. The decoder
improves both recall and correspondence accuracy over either
query-independent coordinate on all three datasets. Relative to the
regional mean, strict recall rises from 59.87\% to 70.10\% on Cambridge,
from 47.03\% to 63.03\% on 7-Scenes, and from 83.71\% to 90.67\% on
12-Scenes. Thus, query-conditioned coordinate prediction improves
localization with ULF-Loc retrieval descriptors as well.

\begin{table}[H]
\centering
\caption{\textbf{Coordinate prediction with ULF-Loc identities.} Metrics follow Table~\ref{tab:coordinate_prediction}.}
\label{tab:ulf_coordinate}
\footnotesize\setlength{\tabcolsep}{3.3pt}
\settowidth{\translationwidth}{\textbf{00.00}}\addtolength{\translationwidth}{0.5pt}\settowidth{\rotationwidth}{\textbf{0.00}}\addtolength{\rotationwidth}{0.5pt}\settowidth{\recallwidth}{\textbf{00.00}}\addtolength{\recallwidth}{0.5pt}
\begin{tabular}{lccccccccc}
\toprule
\multicolumn{1}{l}{\multirow{2}{*}[-0.6ex]{Output}} & \multicolumn{3}{c}{Cambridge} & \multicolumn{3}{c}{7-Scenes} & \multicolumn{3}{c}{12-Scenes} \\
\cmidrule(lr){2-4}\cmidrule(lr){5-7}\cmidrule(lr){8-10}
 & Error$\downarrow$ & $R\uparrow$ & $C\uparrow$ & Error$\downarrow$ & $R\uparrow$ & $C\uparrow$ & Error$\downarrow$ & $R\uparrow$ & $C\uparrow$ \\
\midrule
Center & \metricpair{white}{12.9}{white}{0.22} & \recallcell{white}{58.53} & \recallcell{white}{7.30} & \metricpair{white}{1.08}{white}{0.30} & \recallcell{white}{48.65} & \recallcell{white}{28.97} & \metricpair{white}{0.49}{white}{0.22} & \recallcell{white}{87.18} & \recallcell{white}{13.35} \\
Weighted mean & \metricpair{white}{12.4}{white}{0.23} & \recallcell{white}{59.87} & \recallcell{white}{7.96} & \metricpair{white}{1.15}{white}{0.37} & \recallcell{white}{47.03} & \recallcell{white}{24.51} & \metricpair{white}{0.54}{white}{0.22} & \recallcell{white}{83.71} & \recallcell{white}{11.98} \\
\rowcolor{methodrow}
Decoder & \metricpair{methodrow}{\textbf{9.2}}{methodrow}{\textbf{0.16}} & \recallcell{methodrow}{\textbf{70.10}} & \recallcell{methodrow}{\textbf{11.18}} & \metricpair{methodrow}{\textbf{0.86}}{methodrow}{\textbf{0.27}} & \recallcell{methodrow}{\textbf{63.03}} & \recallcell{methodrow}{\textbf{36.23}} & \metricpair{methodrow}{\textbf{0.41}}{methodrow}{\textbf{0.17}} & \recallcell{methodrow}{\textbf{90.67}} & \recallcell{methodrow}{\textbf{20.90}} \\
\bottomrule
\end{tabular}
\end{table}

\FloatBarrier

{
\subsection{Decoder generalization}
\label{app:decoder_generalization}

\paragraph{Fitting and scoring views.}
To examine the decoders on mapping views absent from fitting, we fit
them on the fitting views only, over the candidate pool before
landmark selection. Table~\ref{tab:fit_scoring} reports the percentage
of correctly retrieved keypoints whose predicted point reprojects
within 5 pixels on the fitting and the scoring views. On the scoring views, the decoder reaches 94.7\%, 85.4\%, and
83.9\% on 7-Scenes, 12-Scenes, and Cambridge, exceeding the weighted
mean by 15.3, 18.7, and 17.3 percentage points. Its median
reprojection error there is 1.2, 2.0, and 2.2 pixels,
compared with 2.6, 3.5, and 3.5 pixels for the weighted mean. The
decoders thus generalize to unseen views.

\begin{table}[H]
\centering
\caption{\textbf{Coordinate accuracy on fitting and scoring views.} Correctly retrieved keypoints (\%) whose predicted point reprojects within 5 pixels. Decoders are fitted on the fitting views.}
\label{tab:fit_scoring}
\small\setlength{\tabcolsep}{7pt}
\begin{tabular}{lcccccc}
\toprule
\multirow{2}{*}[-0.6ex]{Output} & \multicolumn{2}{c}{7-Scenes} & \multicolumn{2}{c}{12-Scenes} & \multicolumn{2}{c}{Cambridge} \\
\cmidrule(lr){2-3}\cmidrule(lr){4-5}\cmidrule(lr){6-7}
 & Fitting & Scoring & Fitting & Scoring & Fitting & Scoring \\
\midrule
Center & 55.2 & 56.0 & 40.1 & 40.2 & 37.2 & 38.2 \\
Weighted mean & 79.1 & 79.4 & 67.2 & 66.7 & 64.7 & 66.6 \\
\rowcolor{methodrow}
Decoder & \textbf{96.6} & \textbf{94.7} & \textbf{94.1} & \textbf{85.4} & \textbf{94.1} & \textbf{83.9} \\
\bottomrule
\end{tabular}
\end{table}

\paragraph{Number of observations.}
To relate decoder accuracy to the number of observations used for
fitting, we group landmarks by the effective observation count of
Eq.~\eqref{eq:effective_observation_count}. Its scene-averaged median
is 239, 72, and 74 per landmark on 7-Scenes, 12-Scenes, and Cambridge.
We divide the landmarks of each scene into five equal-sized groups by
this count and measure correspondence accuracy over all accepted
matches in each group. The decoder achieves the highest accuracy in
all 15 groups. From the group with the fewest observations to the one
with the most, its accuracy rises from 24.0\% to 54.6\% on 7-Scenes,
from 25.6\% to 33.0\% on 12-Scenes, and from 16.8\% to 24.8\% on
Cambridge. Its margin over the weighted mean widens monotonically,
from 4.5, 6.9, and 3.5 percentage points to 15.0, 12.4, and 6.8
points. More observations thus yield more accurate decoders, and
even landmarks with few observations benefit from query-conditioned
decoding.

\subsection{Retrieval outcomes and correspondence quality}
\label{app:retrieval_outcomes}

To examine how the retrieved Gaussian affects coordinate prediction
and pose estimation, we categorize the matches of all query images by
retrieval outcome. \emph{Correct} denotes a retrieved Gaussian that
contributes to the query pixel, the positive criterion of
Table~\ref{tab:identity_retrieval}. \emph{Neighbor} denotes a
non-contributing Gaussian whose region ($\rho=3$) contains the SfM
reference point, and \emph{Far} one whose region does not.
\emph{No reference} collects non-contributing retrievals without a
valid reference.

As shown in Table~\ref{tab:retrieval_outcomes}, the effect of a
retrieval depends on how far the retrieved Gaussian lies from the
observed point. Neighboring retrievals yield decoder correspondences
nearly as accurate as correct ones, 82.9\% to 89.6\% versus 86.7\% to 92.8\%, and
96.0\% to 98.6\% of them become PnP inliers, since overlapping Gaussians
cover the same surface. Only 58.8\%, 42.0\%, and 19.9\% of far retrievals become PnP
inliers, and RANSAC rejects the rest before pose estimation.
Notably, the decoder improves correspondence accuracy over the center
in every class.

\begin{table}[H]
\centering
\caption{\textbf{Correspondences by retrieval outcome.} Entries (\%) are 7-Scenes/12-Scenes/Cambridge. Share is the fraction of accepted matches, $C$ is correspondence accuracy at 5 pixels, and inlier rates use decoder coordinates.}
\label{tab:retrieval_outcomes}
\small\setlength{\tabcolsep}{7pt}
\begin{tabular}{lcccc}
\toprule
Retrieval outcome & Share & $C$, center & $C$, decoder & PnP inlier rate \\
\midrule
Correct & 20.6/21.2/20.1 & 58.4/41.4/40.8 & \textbf{92.8/86.8/86.7} & 99.1/97.4/98.3 \\
Neighbor & 1.6/2.4/1.6 & 50.7/28.9/29.0 & \textbf{89.6/82.9/84.1} & 98.6/96.0/97.7 \\
Far & 20.7/24.9/14.2 & 27.7/12.4/6.0 & \textbf{47.0/30.5/14.9} & 58.8/42.0/19.9 \\
No reference & 57.1/51.5/64.1 & 12.2/4.5/1.2 & \textbf{22.9/11.6/3.3} & 34.5/20.1/7.4 \\
\bottomrule
\end{tabular}
\end{table}
\FloatBarrier
}

\FloatBarrier

\clearpage
\section{Additional Localization Results}
\label{app:additional_results}

\subsection{Correspondence quality and image alignment}
\begin{figure}[!htbp]
  \centering
  \includegraphics[width=\linewidth,height=0.68\textheight,keepaspectratio]{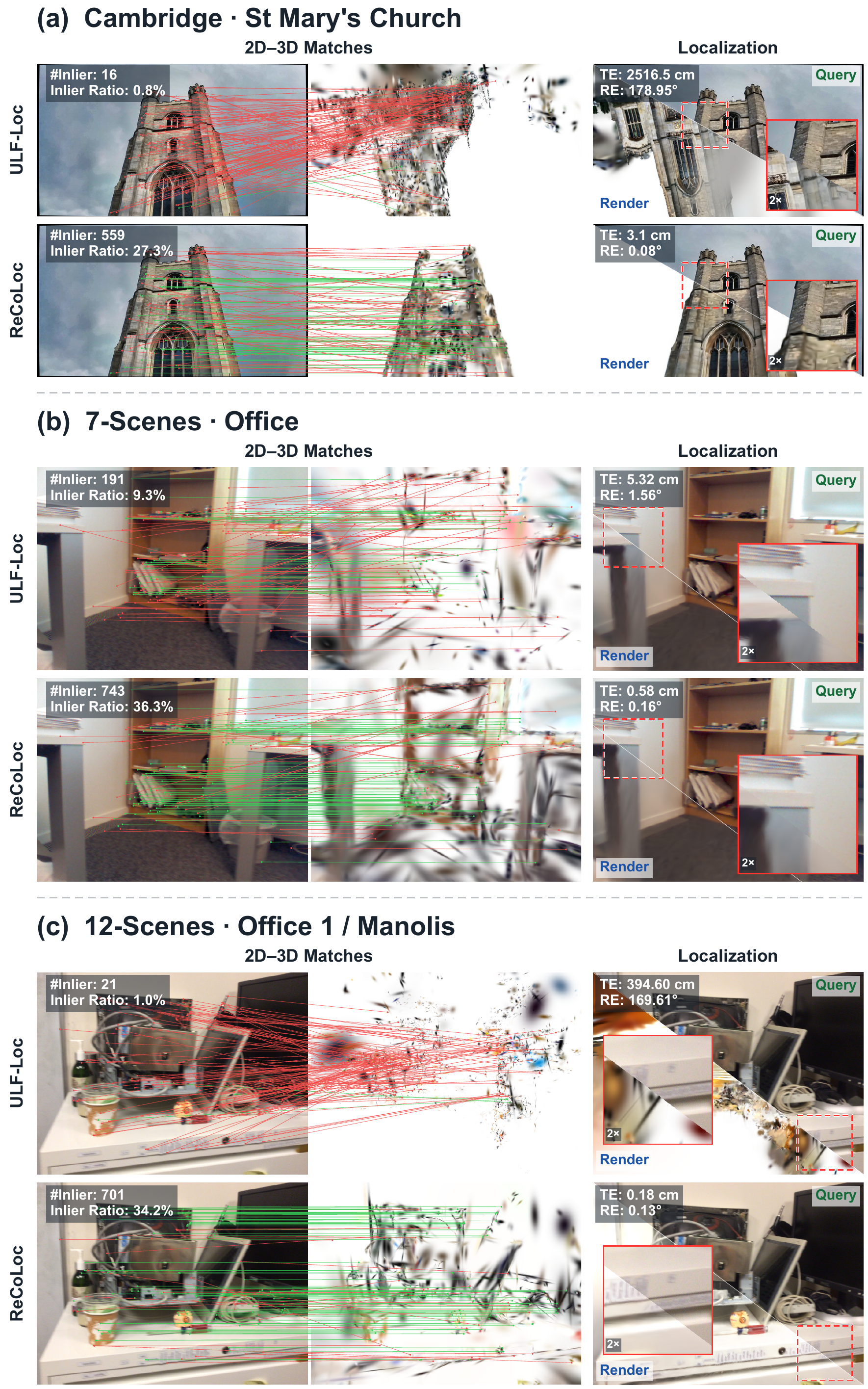}
  \caption{\textbf{2D-3D matching and localization without pose refinement.}
  Across the three datasets, these examples show more correct matches
  and closer query-render alignment with ReCoLoc (bottom) than with
  ULF-Loc (top). \textcolor{matchgreen}{Green}/\textcolor{matchred}{red}
  lines indicate correct/incorrect matches at
  a 5-pixel reprojection threshold. Statistics use all 2,048 matches;
  128 are displayed. The localization panels combine the
  \textcolor{queryview}{query} (upper right) and estimated-pose
  \textcolor{renderview}{rendering} (lower left); the enlarged
  regions show alignment along visible edges. TE/RE denote
  translation/rotation errors.}
  \label{fig:qualitative_matching}
\end{figure}

The examples from the three datasets in
Fig.~\ref{fig:qualitative_matching} illustrate how correspondence
quality affects localization. ReCoLoc yields more geometrically consistent matches,
reflected in higher inlier ratios and lower pose errors. The enlarged
regions make the effect visible: structural edges remain displaced
across the query-render boundary for ULF-Loc, while ReCoLoc aligns
them more closely.

\FloatBarrier

\subsection{Spatial distribution of localization errors}
\label{app:qualitative_localization}

\begin{figure}[htbp]
  \centering
  \includegraphics[width=\linewidth]{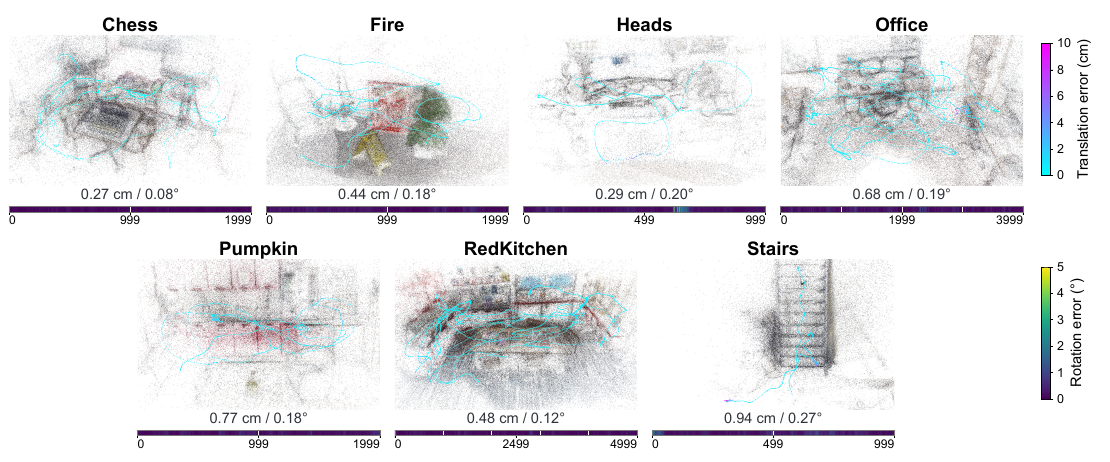}
  \caption{\textbf{Qualitative localization results on 7-Scenes.}
  Camera positions are colored by translation error; the strips show
  rotation error in query order. Values above the strips are median
  translation/rotation errors.}
  \label{fig:ours_pr_errors}
\end{figure}

We visualize localization results across all seven 7-Scenes
environments after two refinement iterations in
Fig.~\ref{fig:ours_pr_errors}. Most query poses
have low translation and rotation errors. Larger residual errors are
concentrated along limited portions of the trajectories, particularly
in Stairs.

\FloatBarrier

\subsection{Per-scene results on 12-Scenes}
\label{app:12scenes_results}

Table~\ref{tab:12scenes_per_scene} gives the results for individual
12-Scenes environments. ReCoLoc reaches an average scene-median error
of 0.33\,cm/$0.14^\circ$ before refinement, with translation medians
below 0.5\,cm in all twelve scenes. One refinement iteration reduces
the average translation error to 0.31\,cm; the average rotation error
is 0.14$^\circ$. Tiny-ReCoLoc also reaches an average scene-median error
of 0.33\,cm/$0.14^\circ$.

\begin{table}[!htbp]
  \centering
  \caption{\textbf{Per-scene localization results on 12-Scenes.} }
  \label{tab:12scenes_per_scene}
  \scriptsize
  \setlength{\tabcolsep}{1.1pt}
  \renewcommand{\arraystretch}{1.15}
  \settowidth{\translationwidth}{0.00}
  \addtolength{\translationwidth}{0.5pt}
  \settowidth{\rotationwidth}{0.00}
  \addtolength{\rotationwidth}{0.5pt}
  \fitnative{%
  \begin{tabular}{cl*{13}{c}}
    \toprule
    & \multirow{2}{*}{Method} & \multicolumn{2}{c}{Apartment 1} & \multicolumn{4}{c}{Apartment 2} & \multicolumn{4}{c}{Office 1} & \multicolumn{2}{c}{Office 2} & \multirow{2}{*}{\shortstack{Avg.$\downarrow$\\{}[cm/$^\circ$]}} \\
    \cmidrule(lr){3-4}\cmidrule(lr){5-8}\cmidrule(lr){9-12}\cmidrule(lr){13-14}
    & & Kitchen & Living & Bed & Kitchen & Living & Luke & Gates362 & Gates381 & Lounge & Manolis & 5a & 5b & \\
    \midrule
    \tablecategory{2}{SCR} & DSAC* & - & - & - & - & - & - & - & - & - & - & - & - & \metricpair{white}{0.5}{white}{0.25} \\
     & ACE & \metricpair{white}{0.53}{white}{0.27} & \metricpair{white}{0.60}{white}{0.19} & \metricpair{white}{0.49}{white}{0.20} & \metricpair{white}{0.63}{white}{0.26} & \metricpair{white}{0.59}{white}{0.23} & \metricpair{white}{0.76}{white}{0.27} & \metricpair{white}{0.69}{white}{0.22} & \metricpair{white}{0.81}{white}{0.32} & \metricpair{white}{0.84}{white}{0.21} & \metricpair{white}{0.76}{white}{0.28} & \metricpair{white}{0.86}{white}{0.33} & \metricpair{white}{0.82}{white}{0.28} & \metricpair{white}{0.7}{white}{0.26} \\
    \noalign{\vskip 1pt}\hdashline\noalign{\vskip 1pt}
    \tablecategory{1}{NeRF} & PNeRFLoc & \metricpair{white}{1.0}{white}{0.6} & \metricpair{white}{1.5}{white}{0.5} & \metricpair{white}{1.2}{white}{0.5} & \metricpair{white}{0.8}{white}{0.4} & \metricpair{white}{1.4}{white}{0.5} & \metricpair{white}{8.1}{white}{3.3} & \metricpair{white}{1.6}{white}{0.7} & \metricpair{white}{8.7}{white}{3.2} & \metricpair{white}{2.3}{white}{0.8} & \metricpair{white}{1.1}{white}{0.5} & - & \metricpair{white}{2.8}{white}{0.9} & \metricpair{white}{2.8}{white}{1.08} \\
    \noalign{\vskip 1pt}\hdashline\noalign{\vskip 1pt}
    \tablecategory{11}{3DGS} & GSplatLoc & \metricpair{white}{1.31}{white}{0.24} & \metricpair{white}{0.68}{white}{0.21} & \metricpair{white}{1.42}{white}{0.24} & \metricpair{white}{0.67}{white}{0.26} & \metricpair{white}{0.54}{white}{0.19} & \metricpair{white}{1.84}{white}{0.31} & \metricpair{white}{1.82}{white}{0.26} & \metricpair{white}{1.99}{white}{0.26} & \metricpair{white}{0.64}{white}{0.22} & \metricpair{white}{0.78}{white}{0.27} & \metricpair{white}{3.66}{white}{0.37} & \metricpair{white}{0.94}{white}{0.27} & \metricpair{white}{1.4}{white}{0.26} \\
     & ACE+GS-CPR & \metricpair{white}{0.46}{white}{0.22} & \metricpair{white}{0.44}{white}{0.17} & \metricpair{white}{0.44}{white}{0.18} & \metricpair{white}{0.40}{white}{0.19} & \metricpair{white}{0.50}{white}{0.20} & \metricpair{white}{0.64}{white}{0.27} & \metricpair{white}{0.57}{white}{0.20} & \metricpair{white}{0.56}{white}{0.24} & \metricpair{white}{0.71}{white}{0.21} & \metricpair{white}{0.51}{white}{0.20} & \metricpair{white}{0.68}{white}{0.27} & \metricpair{white}{0.57}{white}{0.19} & \metricpair{white}{0.5}{white}{0.21} \\
     & STDLoc & \metricpair{white}{0.36}{white}{0.21} & \metricpair{white}{0.49}{white}{0.22} & \metricpair{white}{0.53}{white}{0.25} & \metricpair{white}{0.38}{white}{0.21} & \metricpair{white}{0.46}{white}{0.20} & \metricpair{white}{0.65}{white}{0.29} & \metricpair{white}{0.56}{white}{0.21} & \metricpair{white}{0.51}{white}{0.25} & \metricpair{white}{0.66}{white}{0.24} & \metricpair{white}{0.51}{white}{0.26} & \metricpair{white}{0.91}{white}{0.38} & \metricpair{white}{0.72}{white}{0.27} & \metricpair{white}{0.56}{white}{0.25} \\
     & STDLoc (PR) & \metricpair{rankfirst}{0.24}{rankfirst}{0.15} & \metricpair{ranksecond}{0.26}{ranksecond}{0.13} & \metricpair{rankfirst}{0.25}{rankfirst}{0.11} & \metricpair{rankthird}{0.27}{ranksecond}{0.16} & \metricpair{rankfirst}{0.25}{rankfirst}{0.12} & \metricpair{ranksecond}{0.43}{ranksecond}{0.16} & \metricpair{rankthird}{0.35}{rankthird}{0.14} & \metricpair{rankfirst}{0.29}{rankfirst}{0.13} & \metricpair{white}{0.43}{ranksecond}{0.13} & \metricpair{ranksecond}{0.32}{ranksecond}{0.14} & \metricpair{ranksecond}{0.44}{ranksecond}{0.20} & \metricpair{rankthird}{0.37}{rankthird}{0.15} & \metricpair{ranksecond}{0.33}{rankfirst}{0.14} \\
     & ULF-Loc & \metricpair{white}{0.33}{rankthird}{0.19} & \metricpair{white}{0.45}{white}{0.18} & \metricpair{white}{0.49}{white}{0.22} & \metricpair{white}{0.40}{white}{0.19} & \metricpair{white}{0.40}{white}{0.17} & \metricpair{white}{0.58}{white}{0.23} & \metricpair{white}{0.54}{white}{0.18} & \metricpair{white}{0.51}{white}{0.24} & \metricpair{white}{0.63}{white}{0.17} & \metricpair{white}{0.50}{white}{0.23} & \metricpair{white}{0.62}{white}{0.27} & \metricpair{white}{0.60}{white}{0.24} & \metricpair{white}{0.50}{white}{0.21} \\
     & ULF-Loc (PR) & \metricpair{rankthird}{0.31}{rankthird}{0.19} & \metricpair{white}{0.28}{rankthird}{0.14} & \metricpair{ranksecond}{0.28}{ranksecond}{0.12} & \metricpair{ranksecond}{0.26}{rankthird}{0.17} & \metricpair{rankthird}{0.29}{ranksecond}{0.13} & \metricpair{rankthird}{0.45}{rankthird}{0.17} & \metricpair{white}{0.38}{white}{0.17} & \metricpair{ranksecond}{0.31}{ranksecond}{0.14} & \metricpair{white}{0.45}{rankthird}{0.15} & \metricpair{rankthird}{0.34}{white}{0.17} & \metricpair{rankthird}{0.51}{rankthird}{0.24} & \metricpair{white}{0.44}{white}{0.19} & \metricpair{rankthird}{0.36}{ranksecond}{0.16} \\
     & SplitGS-Loc & \metricpair{white}{0.38}{ranksecond}{0.18} & \metricpair{white}{0.44}{white}{0.20} & \metricpair{white}{0.41}{white}{0.20} & \metricpair{white}{0.36}{white}{0.21} & \metricpair{white}{0.39}{rankthird}{0.15} & \metricpair{white}{0.51}{white}{0.21} & \metricpair{white}{0.42}{white}{0.15} & \metricpair{white}{0.41}{white}{0.19} & \metricpair{white}{0.47}{white}{0.17} & \metricpair{white}{0.41}{white}{0.19} & \metricpair{white}{0.76}{white}{0.30} & \metricpair{white}{0.54}{white}{0.21} & \metricpair{white}{0.46}{white}{0.20} \\
     & SplitGS-Loc (PR) & \metricpair{white}{0.35}{rankthird}{0.19} & \metricpair{white}{0.41}{white}{0.18} & \metricpair{white}{0.38}{white}{0.18} & \metricpair{white}{0.33}{white}{0.18} & \metricpair{white}{0.36}{rankthird}{0.15} & \metricpair{white}{0.49}{white}{0.20} & \metricpair{white}{0.40}{white}{0.15} & \metricpair{white}{0.39}{white}{0.17} & \metricpair{rankthird}{0.42}{white}{0.16} & \metricpair{white}{0.39}{white}{0.18} & \metricpair{white}{0.61}{white}{0.26} & \metricpair{white}{0.49}{white}{0.17} & \metricpair{white}{0.42}{rankthird}{0.18} \\
    \rowcolor{methodrow}
     & \textbf{Tiny-ReCoLoc} & \metricpair{ranksecond}{0.25}{rankfirst}{0.15} & \metricpair{rankthird}{0.27}{rankfirst}{0.12} & \metricpair{rankthird}{0.30}{methodrow}{0.15} & \metricpair{rankthird}{0.27}{rankfirst}{0.14} & \metricpair{rankthird}{0.29}{rankfirst}{0.12} & \metricpair{ranksecond}{0.43}{rankfirst}{0.15} & \metricpair{rankfirst}{0.31}{ranksecond}{0.12} & \metricpair{rankthird}{0.33}{rankthird}{0.15} & \metricpair{ranksecond}{0.40}{ranksecond}{0.13} & \metricpair{rankthird}{0.34}{rankthird}{0.15} & \metricpair{ranksecond}{0.44}{ranksecond}{0.20} & \metricpair{ranksecond}{0.34}{rankfirst}{0.12} & \metricpair{ranksecond}{0.33}{rankfirst}{0.14} \\
    \rowcolor{methodrow}
     & \textbf{ReCoLoc} & \metricpair{ranksecond}{0.25}{rankfirst}{0.15} & \metricpair{rankthird}{0.27}{rankfirst}{0.12} & \metricpair{rankthird}{0.30}{methodrow}{0.15} & \metricpair{rankthird}{0.27}{rankfirst}{0.14} & \metricpair{methodrow}{0.30}{rankfirst}{0.12} & \metricpair{ranksecond}{0.43}{rankfirst}{0.15} & \metricpair{rankfirst}{0.31}{rankfirst}{0.11} & \metricpair{rankthird}{0.33}{rankthird}{0.15} & \metricpair{ranksecond}{0.40}{rankfirst}{0.12} & \metricpair{rankthird}{0.34}{rankthird}{0.15} & \metricpair{ranksecond}{0.44}{ranksecond}{0.20} & \metricpair{ranksecond}{0.34}{rankfirst}{0.12} & \metricpair{ranksecond}{0.33}{rankfirst}{0.14} \\
    \rowcolor{methodrow}
     & \textbf{ReCoLoc (PR)} & \metricpair{ranksecond}{0.25}{rankfirst}{0.15} & \metricpair{rankfirst}{0.25}{rankfirst}{0.12} & \metricpair{ranksecond}{0.28}{rankthird}{0.14} & \metricpair{rankfirst}{0.25}{rankthird}{0.17} & \metricpair{ranksecond}{0.26}{rankfirst}{0.12} & \metricpair{rankfirst}{0.42}{ranksecond}{0.16} & \metricpair{ranksecond}{0.32}{ranksecond}{0.12} & \metricpair{rankfirst}{0.29}{rankfirst}{0.13} & \metricpair{rankfirst}{0.38}{rankfirst}{0.12} & \metricpair{rankfirst}{0.29}{rankfirst}{0.13} & \metricpair{rankfirst}{0.40}{rankfirst}{0.18} & \metricpair{rankfirst}{0.30}{ranksecond}{0.13} & \metricpair{rankfirst}{0.31}{rankfirst}{0.14} \\
    \bottomrule
  \end{tabular}}
\end{table}

\FloatBarrier

{
\subsection{Pose refinement under a common protocol}
\label{app:common_refinement}

Tables~\ref{tab:cambridge_sota}-\ref{tab:recall} report each method with
its own refinement. To compare the initial poses under one protocol,
we refine the direct-matching poses of STDLoc, ULF-Loc, and SplitGS-Loc
with the refinement of Section~\ref{sec:camera_localization}, using the
same 3DGS map, matcher, rendering resolution, and number of iterations
as ReCoLoc. As shown in Fig.~\ref{fig:common_refinement}, ReCoLoc
achieves the highest strict recall on both indoor datasets, leading by
2.19 to 6.38 percentage points. Under identical refinement, the advantage
of ReCoLoc originates from its more accurate initial poses.

\begin{figure}[H]
\centering
\includegraphics[width=0.7\linewidth]{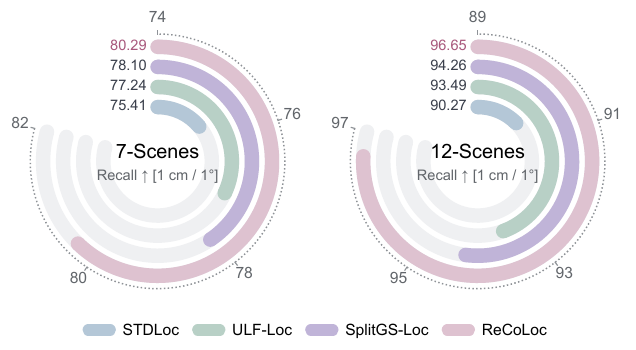}
\caption{\textbf{Pose refinement under a common protocol.} Strict recall (\%) at 1\,cm/$1^\circ$ after refining each method's initial poses with the same RGB rendering and matching procedure, with two iterations on 7-Scenes and one on 12-Scenes.}
\label{fig:common_refinement}
\end{figure}
\FloatBarrier
}

\clearpage
{
\section{Robustness Analysis}
\label{app:robustness}

\subsection{Sparse mapping views}
\label{app:sparse_views}

To evaluate the sensitivity to observation coverage, we subsample the
mapping views used to build landmarks and fit decoders to 50\% and
25\%, keeping the RGB 3DGS reconstruction unchanged. As shown in
Table~\ref{tab:sparse_views}, with 25\% of the mapping views strict
recall decreases by 0.91, 2.66, and 2.97 percentage points on
7-Scenes, 12-Scenes, and Cambridge without refinement, and by 0.56 and
1.47 points after refinement. The decoders thus remain reliable under
sparse observations.

\begin{table}[H]
\centering
\caption{\textbf{Sparse mapping views.} Strict recall (\%) when landmarks and decoders are built from a subset of the mapping views.}
\label{tab:sparse_views}
\small\setlength{\tabcolsep}{8pt}
\begin{tabular}{lccccc}
\toprule
\multirow{2}{*}[-0.6ex]{Mapping views} & \multicolumn{3}{c}{Without refinement} & \multicolumn{2}{c}{With refinement} \\
\cmidrule(lr){2-4}\cmidrule(lr){5-6}
 & 7-Scenes & 12-Scenes & Cambridge & 7-Scenes & 12-Scenes \\
\midrule
\rowcolor{black!7}
100\% & 68.33 & 94.94 & 81.78 & 80.29 & 96.65 \\
50\% & 68.08 & 94.19 & 80.39 & 80.37 & 96.22 \\
25\% & 67.42 & 92.28 & 78.81 & 79.73 & 95.18 \\
\bottomrule
\end{tabular}
\end{table}

\subsection{Viewpoint distance to the mapping views}
\label{app:viewpoint_distance}

To examine decoding at viewpoints far from the mapping trajectory, we
sort the queries of each dataset by translation distance to the nearest
mapping camera and divide them into five equal-sized groups, and do the
same by rotation relative to that camera, which yields 30 query groups.
Correspondence accuracy is computed over the accepted matches in each
group, and strict recall over its queries.
Table~\ref{tab:viewpoint_distance} reports the five translation
groups. The decoder outperforms both the center and the weighted mean
in correspondence accuracy and strict recall in all 30 groups. In the
farthest translation group, it exceeds the weighted mean by 7.34,
8.39, and 3.69 percentage points in correspondence accuracy and by
10.82, 2.16, and 10.41 points in strict recall on 7-Scenes, 12-Scenes,
and Cambridge. The rotation-based groups lead to the same conclusion.

\begin{table}[H]
\centering
\caption{\textbf{Viewpoint distance to the nearest mapping camera.} Correspondence accuracy $C$ (\%) at 5 pixels and strict recall $R$ (\%) without refinement for five equal-sized query groups sorted by translation distance. $R$ is computed over the queries of each group.}
\label{tab:viewpoint_distance}
\small\setlength{\tabcolsep}{4.5pt}
\begin{tabular}{lccccccccc}
\toprule
\multirow{2}{*}[-0.6ex]{Query group} & \multicolumn{3}{c}{7-Scenes} & \multicolumn{3}{c}{12-Scenes} & \multicolumn{3}{c}{Cambridge} \\
\cmidrule(lr){2-4}\cmidrule(lr){5-7}\cmidrule(lr){8-10}
 & Center & Mean & Decoder & Center & Mean & Decoder & Center & Mean & Decoder \\
\midrule
\multicolumn{10}{l}{\textit{Correspondence accuracy $C$}} \\
1 (nearest) & 29.71 & 39.56 & \textbf{51.50} & 15.20 & 25.51 & \textbf{38.02} & 10.09 & 18.01 & \textbf{23.72} \\
2 & 28.93 & 38.57 & \textbf{50.39} & 14.34 & 23.23 & \textbf{34.17} & 10.42 & 18.68 & \textbf{24.69} \\
3 & 28.47 & 37.58 & \textbf{49.17} & 13.84 & 21.99 & \textbf{31.99} & 10.08 & 17.67 & \textbf{23.15} \\
4 & 25.95 & 34.13 & \textbf{44.57} & 13.14 & 20.66 & \textbf{30.32} & 10.45 & 17.99 & \textbf{23.07} \\
5 (farthest) & 19.18 & 25.25 & \textbf{32.59} & 13.14 & 19.96 & \textbf{28.35} & 9.40 & 15.78 & \textbf{19.47} \\
\midrule
\multicolumn{10}{l}{\textit{Strict recall $R$}} \\
1 (nearest) & 18.24 & 53.03 & \textbf{71.00} & 88.94 & 96.97 & \textbf{97.41} & 81.25 & 84.11 & \textbf{88.28} \\
2 & 24.91 & 57.68 & \textbf{71.41} & 84.95 & 94.12 & \textbf{96.71} & 77.02 & 81.98 & \textbf{85.38} \\
3 & 24.74 & 55.65 & \textbf{71.97} & 81.75 & 92.99 & \textbf{94.81} & 71.09 & 75.00 & \textbf{82.29} \\
4 & 25.12 & 58.29 & \textbf{70.56} & 80.10 & 91.35 & \textbf{94.03} & 68.93 & 73.37 & \textbf{80.68} \\
5 (farthest) & 17.41 & 47.97 & \textbf{58.79} & 79.43 & 88.33 & \textbf{90.49} & 59.64 & 60.94 & \textbf{71.35} \\
\bottomrule
\end{tabular}
\end{table}

\subsection{Appearance changes}
\label{app:appearance_changes}

To assess the sensitivity to appearance changes, we localize
photometrically perturbed queries against the unchanged maps without
refinement. The conditions are darker (gamma 2.0), brighter
(gamma 0.5), and a synthetic low-light condition, which scales
intensity by 0.25 after gamma 1.5 and adds Gaussian noise with standard
deviation 0.02. As shown in Fig.~\ref{fig:appearance_changes}, under
the darker and brighter conditions the strict recall of the decoder
changes by at most 1.42 percentage points. Under the low-light
condition, recall decreases for all three coordinate outputs, while
the decoder remains the most accurate output for every condition and
dataset. Query-conditioned decoding thus retains its advantage under
appearance changes.

\begin{figure}[H]
\centering
\includegraphics[width=\linewidth]{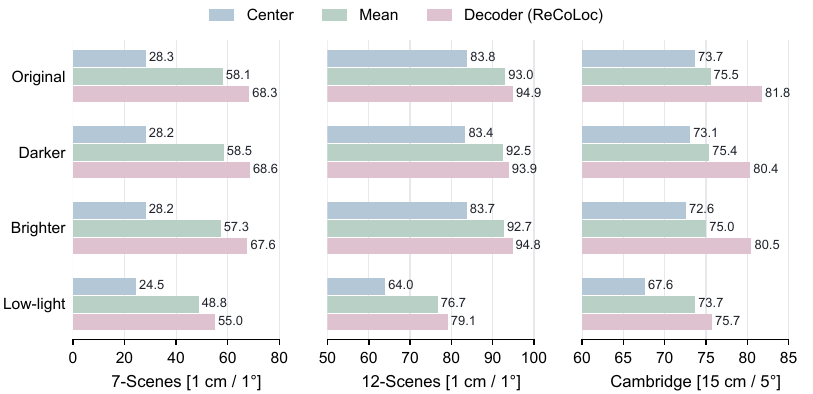}
\caption{\textbf{Localization under appearance changes.} Strict recall
(\%) without refinement for the three coordinate outputs on
photometrically perturbed queries against unchanged maps.}
\label{fig:appearance_changes}
\end{figure}
\FloatBarrier
}

\clearpage
\section{Computational Cost}
\label{app:cost}

We measure inference on an NVIDIA RTX 4090 with an Intel
Xeon Platinum 8368Q CPU. For each scene, we select 100 uniformly spaced
queries and average their runtimes over three runs after 20 warm-up
queries. Table~\ref{tab:stage_cost} separates match
construction from pose estimation and refinement.

\begingroup
\setlength{\intextsep}{8pt}
\paragraph{Query-time cost.}
Retrieval and coordinate decoding together require
1.31-1.39\,ms across the datasets, while PnP accounts for most of the
initial localization time. Tiny-ReCoLoc combines retrieval and decoding
in a single kernel, taking 0.33\,ms on Cambridge and 0.30\,ms on each
indoor dataset. ReCoLoc takes 110.67\,ms on 7-Scenes and 88.99\,ms on
12-Scenes including refinement.

\begin{table}[H]
\centering\small
\caption{\textbf{Localization runtime.} Mean time per query (ms), averaged over scenes.}
\label{tab:stage_cost}
\setlength{\tabcolsep}{7pt}
\begin{tabular}{lccc}
\toprule
Stage & Cambridge & 7-Scenes & 12-Scenes \\
\midrule
Feature extraction & 25.75 & 2.98 & 9.75 \\
Identity retrieval & 0.77 & 0.75 & 0.76 \\
Coordinate decoding & 0.62 & 0.56 & 0.57 \\
PnP & 101.85 & 56.51 & 53.12 \\
\rowcolor{methodrow}
\textbf{Total (w/o PR)} & \textbf{128.99} & \textbf{60.79} & \textbf{64.21} \\
\midrule
Iteration 1 & - & 25.42 & 24.78 \\
Iteration 2 & - & 24.46 & - \\
\rowcolor{methodrow}
\textbf{Total (with PR)} & - & \textbf{110.67} & \textbf{88.99} \\
\bottomrule
\end{tabular}
\end{table}

We compare ReCoLoc with ULF-Loc on 7-Scenes using SuperPoint and identical PoseLib settings and report the stage-wise runtime in Fig.~\ref{fig:runtime_comparison}. Total localization time decreases from 129.78\,ms to 60.79\,ms, primarily through the PnP stage, which falls from 126.06\,ms to 56.51\,ms. This is because ReCoLoc raises the mean PnP inlier ratio from 39.21\% to 53.39\%, which makes consistent pose hypotheses more likely during RANSAC-based robust estimation. Notably, coordinate decoding takes 0.56\,ms per query.

\begin{figure}[H]
\centering
\includegraphics[width=\linewidth]{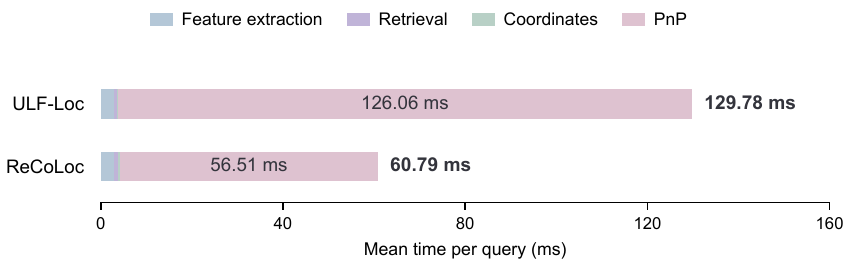}
\caption{\textbf{Runtime comparison on 7-Scenes.}}
\label{fig:runtime_comparison}
\end{figure}

\paragraph{Map construction.}
Table~\ref{tab:map_cost} lists the cost on one scene from each dataset.
Starting from a pretrained RGB 3DGS, map construction takes
1.76-4.23 minutes. It comprises multiview observation
collection, descriptor and decoder fitting, and landmark selection.

\begin{table}[H]
\centering\small
\caption{\textbf{Map construction cost.} Time to build localization maps from pretrained RGB 3DGS. GPU memory is peak allocated/reserved memory.}
\label{tab:map_cost}
\setlength{\tabcolsep}{7pt}
\begin{tabular}{lccc}
\toprule
Scene & Mapping views & Time (min) & GPU memory (MiB) \\
\midrule
King\textquotesingle s College & 1220 & 4.23 & 2368/3894 \\
Fire & 2000 & 3.06 & 3736/4628 \\
Apartment 1 Kitchen & 744 & 1.76 & 1521/1978 \\
\bottomrule
\end{tabular}
\end{table}

\endgroup
\FloatBarrier

\section{Limitations and Future Work}
\label{app:limitations}

Without ground-truth scene coordinates, ReCoLoc learns coordinate functions from the maximum-density point of each Gaussian along a mapping ray. These pseudo-coordinate targets lie on the image ray, but depend on the fitted Gaussian geometry and can deviate from the physical surface. As shown in Table~\ref{tab:decoder_geometry}, the targets of one SfM track are consistent across views, yet they remain offset from the triangulated point, and the decoder leaves the error component along the query ray almost unchanged. The predicted points therefore serve PnP-based pose estimation, which depends mainly on the lateral component, better than tasks that require metrically accurate depth.

Future work could reduce this along-ray offset. Replacing the targets with rendered-depth points or SfM track points lowers localization accuracy (Appendix~\ref{app:region_partitions}), suggesting that multiview constraints or depth observations should complement each Gaussian's own geometry rather than replace it.

\end{document}